\documentclass[pdflatex,sn-mathphys-num]{sn-jnl}

\usepackage{graphicx}%
\usepackage{multirow}%
\usepackage{amsmath,amssymb,amsfonts}%
\usepackage{amsthm}%
\usepackage{mathrsfs}%
\usepackage[title]{appendix}%
\usepackage{xcolor}%
\usepackage{textcomp}%
\usepackage{manyfoot}%
\usepackage{booktabs}%
\usepackage{algorithm}%
\usepackage{algorithmicx}%
\usepackage{algpseudocode}%
\usepackage{listings}
\usepackage{subcaption}%

\theoremstyle{thmstyleone}%

\theoremstyle{thmstyletwo}%

\theoremstyle{thmstylethree}%

\begin{document}

\title[]{Experimental Validation of a Hybrid Geometric Computed Torque Controller for a Quadrotor with an Attached 2-DOF Robot Manipulator}

\author*[1,2]{\fnm{Stamatina C.} \sur{Barakou}}\email{stamatina.barakou@du.edu}

\author[2,3]{\fnm{Lorenzo} \sur{Bonelli}}\email{lorenzo.bonelli@studenti.polito.it}

\author[2]{\fnm{Omar Manaf} \sur{Azzawi}}\email{Omar.Azzawi@du.edu}

\author[1,4]{\fnm{Costas S.} \sur{Tzafestas}}\email{ktzaf@cs.ntua.gr}

\author[4,5]{\fnm{Kimon P.} \sur{Valavanis}}\email{kimon.valavanis@du.edu}

\affil*[1]{\orgdiv{School of Electrical and Computer Engineering}, \orgname{National Technical University of Athens}, \orgaddress{\postcode{15773} \city{Athens}, \country{Greece}}}

\affil[2]{\orgdiv{Department of Electrical and Computer Engineering}, \orgname{University of Denver}, \orgaddress{\city{Denver}, \state{CO} \postcode{80210}, \country{USA}}}

\affil[3]{\orgdiv{DIMEAS Department of Mechanical and Aerospace Engineering}, \orgname{Politecnico di Torino}, \orgaddress{\postcode{10129} \city{Turin}, \country{Italy}}}

\affil[4]{\orgdiv{HERON Robotics Center of Excellence}, \orgname{Athena Research Center}, \orgaddress{\postcode{15125} \city{Athens}, \country{Greece}}}

\affil[5]{\orgdiv{John Evans Professor Emeritus}, \orgname{University of Denver}, \orgaddress{\city{Denver}, \state{CO} \postcode{80210}, \country{USA}}}

\abstract{In this work, a hybrid geometric computed-torque (CT) controller for a custom-built quadrotor with an attached 2-DOF planar manipulator is implemented on an unmodified PX4 autopilot and evaluated in Software-In-The-Loop (SITL)/Gazebo simulations and in outdoor flights. The CT controller is analytically derived from the fully coupled 8-DoF Euler-Lagrange (EL) model of the system, and was tested only in RotorS simulations in prior work. The direct rotor allocation of the RotorS implementation is replaced by the MAVROS AttitudeTarget interface of the PX4 autopilot, commanding the attitude setpoint of the geometric law together with the EL model-derived thrust. The thrust and the manipulator joint torques are obtained from the same generalized force vector of the CT law, with the joint torques bypassing the flight stack. A cross-simulator comparison (RotorS vs. PX4 SITL) assesses the cost of the attitude interface, showing that the arm-side advantage is preserved while the base-side improvement is partially absorbed by PX4’s inner attitude loop. For the outdoor flights, the joint friction of the geared servos is identified on the bench and compensated in flight. The CT controller is compared against a decoupled geometric PD baseline that shares an identical joint feedback loop and differs only in the model-based terms, namely the EL model-derived thrust and the arm feedforward. Across three scenarios of increasing base excitation, the Joint 2 tracking error (RMSE) is lower in every scenario, by up to 55\% in the helix, with comparable base tracking under both controllers, consistent with the simulation prediction. The individual model terms are further analyzed using the recorded flight data; the model-based force in the thrust command follows the commanded base acceleration, the two base-to-arm coupling terms on the proximal joint grow with it but with opposite signs, largely canceling each other, and the identified friction term removes the deadband in which the baseline stalls on the distal joint.}


\maketitle

\section{Introduction}

UAV applications have evolved to include passive and active environment interaction tasks~\cite{2,1,5}. Aerial manipulation~\cite{7} addresses these needs by equipping multirotors with robotic arms, but the attached arm generates coupling forces that destabilize flight dynamics, creating complex nonlinear behavior compounded by underactuation and weight constraints~\cite{8}. Control strategies spanning coupled and decoupled formulations have been analyzed in~\cite{10}; coupled approaches achieve higher precision at the cost of implementation complexity, while decoupled methods offer simplicity but degrade during dynamic tasks. Geometric controllers have shown promise in outdoor experiments~\cite{15} but account for
the arm at most through the system's inertia, and pure computed torque control has proven effective~\cite{17} but relies on simplified mass matrix formulations that decouple translation--attitude interactions. A hybrid approach combining geometric control with fully coupled computed torque inverse dynamics was proposed in~\cite{25}, demonstrating significant improvements in tracking accuracy and actuator efficiency in simulation.

Experimental validation of coupled aerial manipulation controllers has largely relied on custom autopilot implementations or modified flight stacks~\cite{20,30,31,32}, limiting transferability to industry-standard frameworks. Although flight stacks such as PX4~\cite{29} expose multiple off-board control interfaces, how these interact with coupled inverse dynamics controllers for aerial manipulation remains largely unaddressed. In cases where standard autopilots are used, coupling is typically handled as an estimated
disturbance rather than by model inversion. 
In~\cite{26} a feedforward coupling disturbance compensator is injected into a cascade PID on a Pixhawk via MAVROS. In~\cite{14} attitude setpoints from an MPC--DOB outer loop are sent to a Pixhawk FCU with the coupling handled through a disturbance observer, and in~\cite{27} PX4 and ROS2 are used to validate controllers for a fully actuated hexarotor without a robotic arm.

Laboratory experiments with coupled controllers exist also; the unified-model adaptive sliding-mode controller of~\cite{20} was demonstrated indoors under motion-capture positioning with the controller running off-board, and the robust design of~\cite{32} represents the coupling through variable inertia parameters and rejects it as a disturbance. Outdoor flight experiments with multi-DoF arms have also been reported, but mostly under partially coupled or decoupled architectures and at low speeds~\cite{10}. A helicopter carrying a
7-DoF industrial manipulator~\cite{34} compensates the arm's effect through center-of-gravity adjustments, and an octocopter with a 7-DoF arm~\cite{35} combines integral backstepping on the vehicle with an admittance controller on the arm. The coupled design among them is considered in~\cite{15} where the arm is lumped into a
center-of-inertia model, and the reported position errors are approximately $0.5$~m. However, the individual terms of the coupled model are neither commanded as feedforward through a standard autopilot nor verified in the flight data.

In this research, the hybrid geometric computed torque controller of~\cite{25}, derived for the fully coupled 8-DoF EL model of the quadrotor--manipulator system, is implemented on the PX4 autopilot framework and validated in two steps. In the first step, the controller is implemented through the MAVROS \texttt{AttitudeTarget} interface; the attitude setpoint of the geometric law is commanded together with the EL-model-derived thrust,
extracted from the computed torque generalized force vector, to PX4's inner attitude loop, while the manipulator joint torques, taken from the same vector, are commanded independently of the flight stack. The implementation is validated in Gazebo Classic SITL studies against a decoupled geometric PD baseline in two cases: Hovering with sinusoidal arm motion, and circular trajectory tracking with simultaneous arm motion. A cross-simulator comparison against the RotorS implementation of~\cite{25} characterizes for the first time
the cost of the attitude interface approach for coupled aerial manipulation controllers and yields the transfer prediction tested in the second step. The implementation is structured as a ROS package, so the simulation stage exercises the same package later deployed on the flight platform.

In the second step, the implementation is validated in outdoor flight experiments on a custom aerial manipulator, a Holybro X500-class quadrotor with an unmodified PX4 autopilot, a Raspberry Pi~4 companion computer, and a two-link planar arm actuated by Dynamixel servos in current-control mode. The joint friction of both servos is identified on the bench with per-joint Coulomb and viscous coefficients and compensated in flight. The controller is compared against a decoupled geometric PD baseline across three cases of
increasing base excitation: Hovering with sinusoidal arm motion, a longitudinal surge with simultaneous arm motion, and a helical trajectory with simultaneous arm motion. Both controllers share the identical joint feedback loop in a servo bridge and the identical geometric attitude law. They differ only in the model-based terms, namely the EL-derived thrust and the arm feedforward, which comprises the rigid-body terms of the coupled model and the identified Coulomb friction term. The comparison therefore isolates the contribution of the model-based feedforward on real hardware. The recorded feedforward and the measured flight states are analyzed term by term to separate the share of friction, of the arm's own dynamics and of the base-to-arm coupling. To the best of the authors' knowledge, this is the first study in which a coupled Euler--Lagrange feedforward for aerial manipulation is commanded in outdoor flights on an unmodified PX4 autopilot and its individual model terms are analyzed in the recorded flight data. The experimental results also indicate that the arm-side benefit is retained through the AttitudeTarget interface, while the base-side benefit observed in simulation~[1] is not reproduced, which motivates the use of direct thrust and torque setpoints in future work.

The rest of the paper is organized as follows. Section~\ref{sec:model} presents the system model. Section~\ref{sec:control} describes the control architecture and the PX4 interface. Section~\ref{sec:sitl} presents the SITL validation. Section \ref{sec:discussion_cross} discusses the cross-simulator comparison. Section~\ref{sec:results} presents the outdoor flight experiments and results. Section~\ref{sec:conclusion} concludes the paper.

\begin{figure}[]
    \centering
    \includegraphics[width=0.4\textwidth]{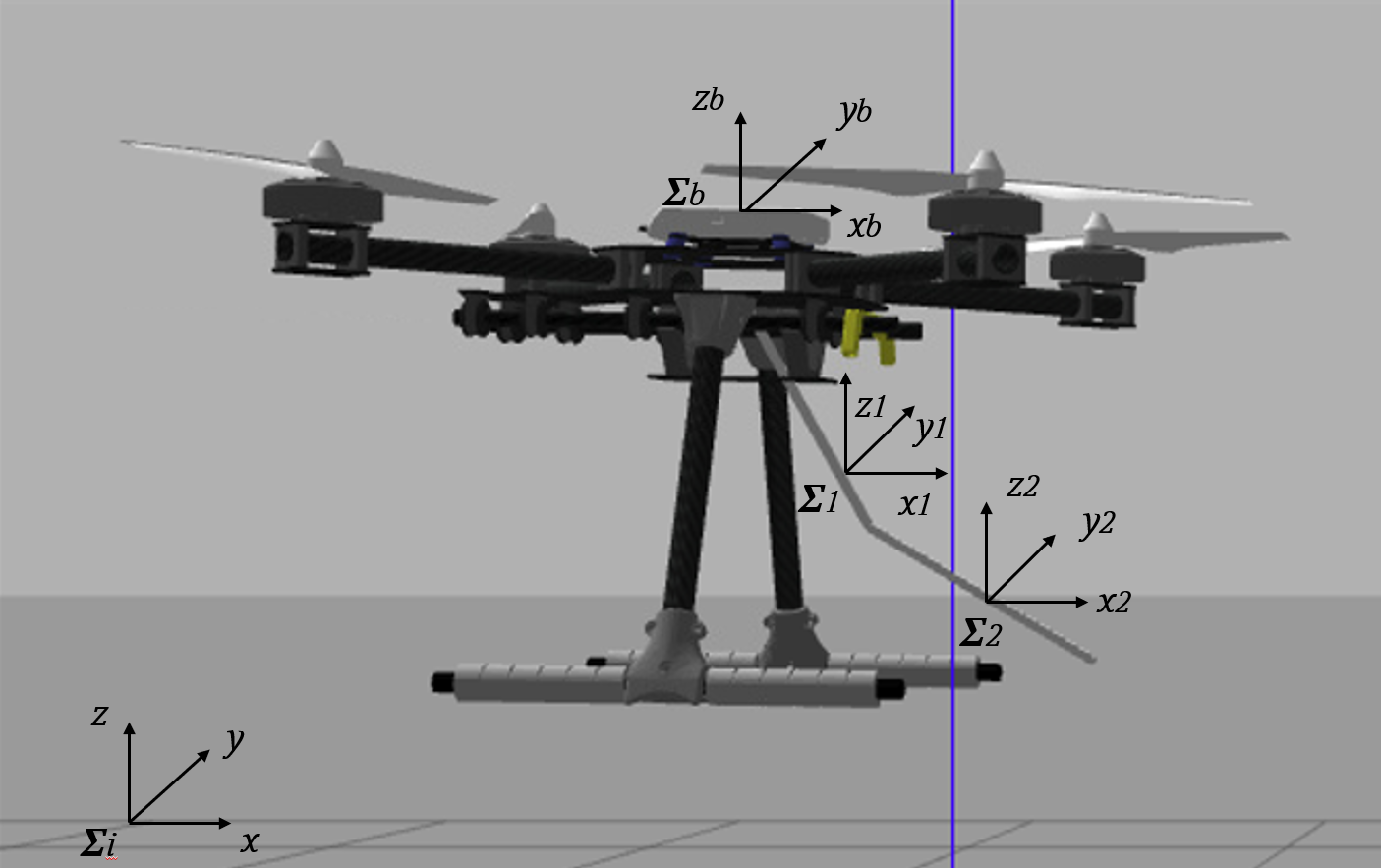}\hfill
    \caption{System configuration with reference frames}\label{fig:configuration}
\end{figure}

\begin{figure}[]
    \centering
    \includegraphics[width=0.4\textwidth]{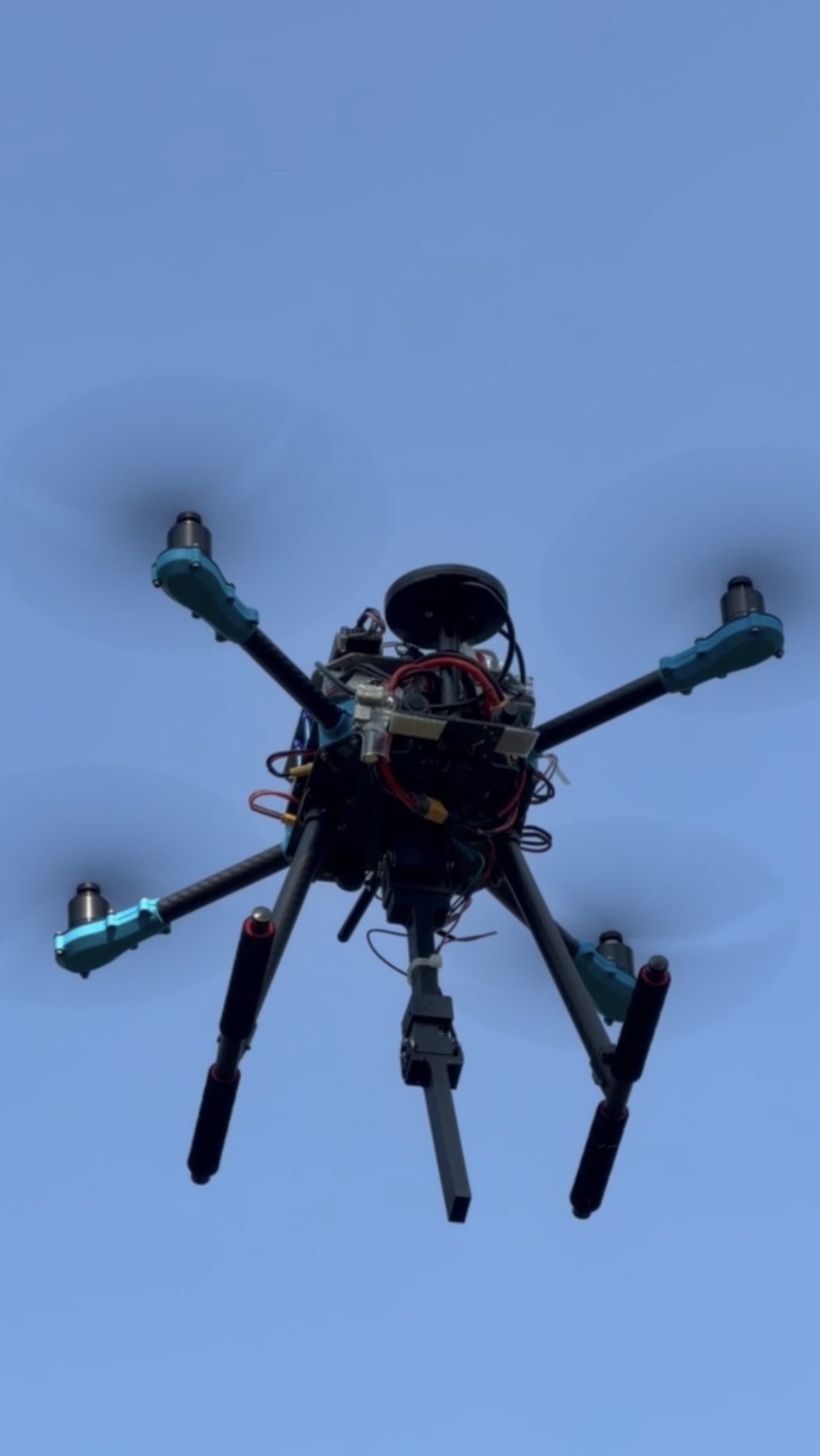}\hfill
    \caption{Quadrotor with 2-DoF arm in flight}\label{fig:configuration2}
\end{figure}

\begin{figure}[]
    \centering
    \includegraphics[width=0.4\textwidth]{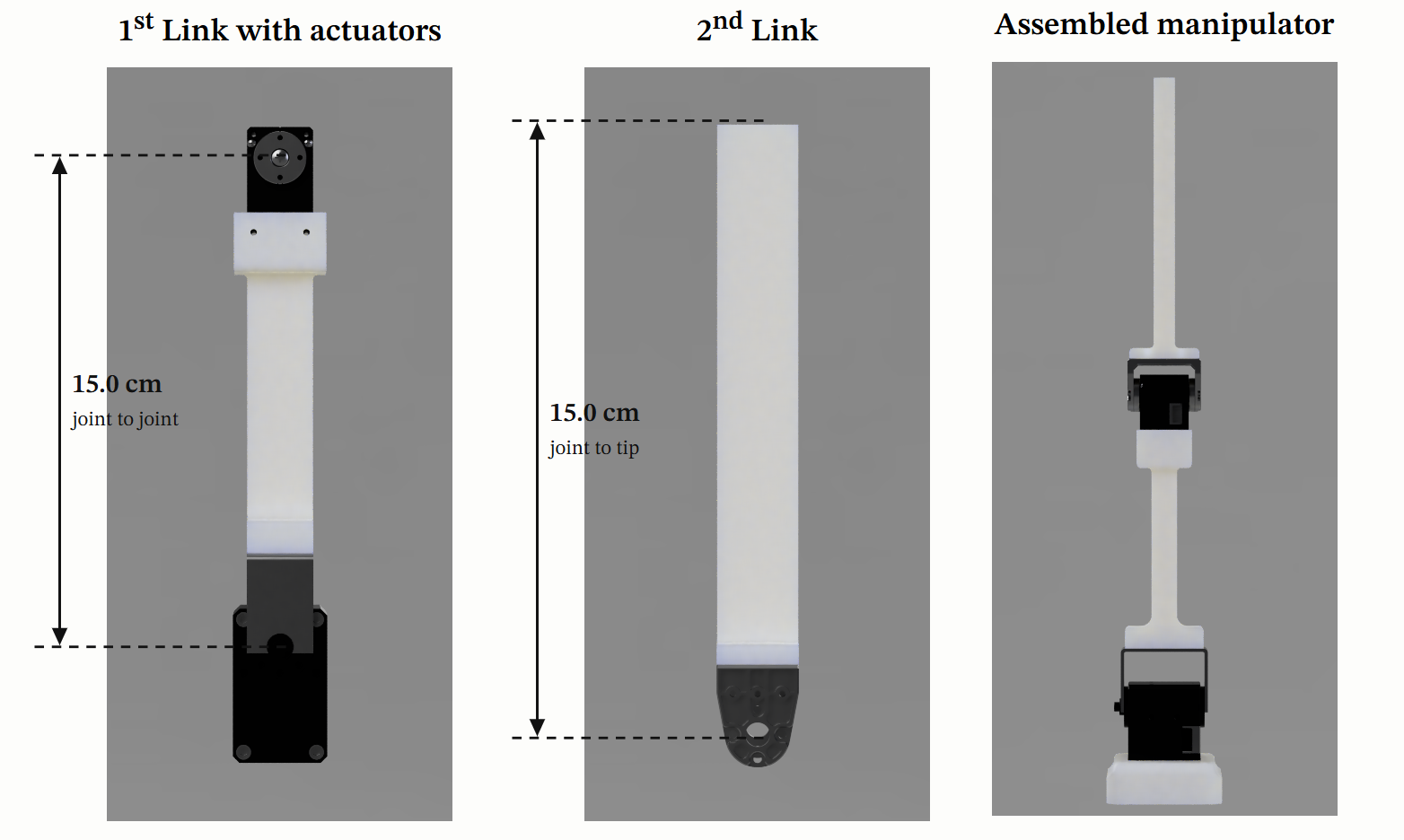}\hfill
    \caption{Specification of each link of the 2-DOF planar manipulator. Each link has a length of 15.0 cm. The 1st link carries the base actuator (Dynamixel XM430-W210, 28.5 × 46.5 × 34 mm) and the elbow actuator (Dynamixel XC330-M288, 20 × 34 × 26 mm); the 2nd link attaches to the elbow actuator horn.}\label{fig:arm}
\end{figure}

\section{System Model}
\label{sec:model}

The system consists of a quadrotor with an attached 2-DOF planar manipulator (Fig.~\ref{fig:configuration}). An inertial frame $\Sigma_I$, a body frame $\Sigma_b$ at the quadrotor centre of mass, and an end-effector frame $\Sigma_{ee}$ are defined. Both joints rotate about the body $y_b$ axis, constraining the arm motion to the sagittal
plane ($x_b$--$z_b$). The generalized coordinates are:
\begin{equation}
\mathbf{q} = [\mathbf{p}^\top,\ \boldsymbol{\Phi}^\top,\
\boldsymbol{\eta}^\top]^\top
= [x,\ y,\ z,\ \phi,\ \theta,\ \psi,\
\eta_1,\ \eta_2]^\top \in \mathbb{R}^8
\label{eq:gen_coords}
\end{equation}
where $\mathbf{p}\in\mathbb{R}^3$ is the quadrotor position in $\Sigma_I$, $\boldsymbol{\Phi}=[\phi,\theta,\psi]^\top$ are ZYX Euler angles, and $\boldsymbol{\eta}=[\eta_1, \eta_2]^\top$ are the joint angles. The body angular velocity satisfies $\boldsymbol{\omega}_b = Q(\phi,\theta)\dot{\boldsymbol{\Phi}}$, with $Q$ the standard
Euler-rate mapping. The inertial position of component $i$ (link COMs and end-effector) is $\mathbf{p}_{i} = \mathbf{p} + R_t(\boldsymbol{\Phi})\,\mathbf{p}_{i}^b(\boldsymbol{\eta})$, where $R_t\in SO(3)$ is the rotation from $\Sigma_b$ to $\Sigma_I$ and $\mathbf{p}_{i}^b(\boldsymbol{\eta})$ is the body-frame position of component $i$. Full kinematic derivations are provided in~\cite{25}.

Using the Euler--Lagrange (E-L) formulation for the unified 8-DOF system, the dynamics are~\cite{25}:
\begin{equation}
\mathbf{M}(\mathbf{q})\ddot{\mathbf{q}} +
\mathbf{C}(\mathbf{q},\dot{\mathbf{q}})\dot{\mathbf{q}} +
\mathbf{G}(\mathbf{q}) = \boldsymbol{\tau}
\label{eq:el}
\end{equation}
where $\mathbf{M}(\mathbf{q})\in\mathbb{R}^{8\times8}$ is symmetric positive definite, $\mathbf{C}(\mathbf{q}, \dot{\mathbf{q}})\in\mathbb{R}^{8\times8}$ contains Coriolis and
centrifugal terms, and $\mathbf{G}(\mathbf{q})\in\mathbb{R}^8$ is the gravity vector. The mass matrix has the floating-base block structure:
\begin{equation}
\mathbf{M}(\mathbf{q})=
\begin{bmatrix}
\mathbf{M}_{qq} & \mathbf{M}_{q\eta}\\
\mathbf{M}_{q\eta}^\top & \mathbf{M}_{\eta\eta}
\end{bmatrix}
\label{eq:mass_block}
\end{equation}
where $\mathbf{M}_{qq}\in\mathbb{R}^{6\times6}$ is the base inertia including configuration-dependent arm contributions, $\mathbf{M}_{\eta\eta}\in\mathbb{R}^{2\times2}$ is the arm inertia, and $\mathbf{M}_{q\eta}\in\mathbb{R}^{6\times2}$ captures base--arm
inertial coupling. The Coriolis matrix has the same block structure, where the off-diagonal blocks $\mathbf{C}_{q\eta}$ and $\mathbf{C}_{\eta q}$ are the velocity-dependent coupling between the base and the joints.

The model~\eqref{eq:el} contains the rigid-body terms of the coupled system. On the physical arm, the dominant joint-level effect outside~\eqref{eq:el} is the friction of the geared servo actuators, described per joint by the standard Coulomb--viscous model
$F_{v,i}\dot{\eta}_i + F_{s,i}\,\mathrm{sgn}(\dot{\eta}_i)$~\cite{19}. The friction coefficients were identified on the bench before the flights; the identification and the resulting values are given in Section~\ref{sec:setup}, and the compensation built on them is part of the control architecture below.

\section{Control Architecture}
\label{sec:control}

\subsection{Overview}
\label{sec:control_overview}

\begin{figure*}[t]
\centering
\includegraphics[width=\textwidth]{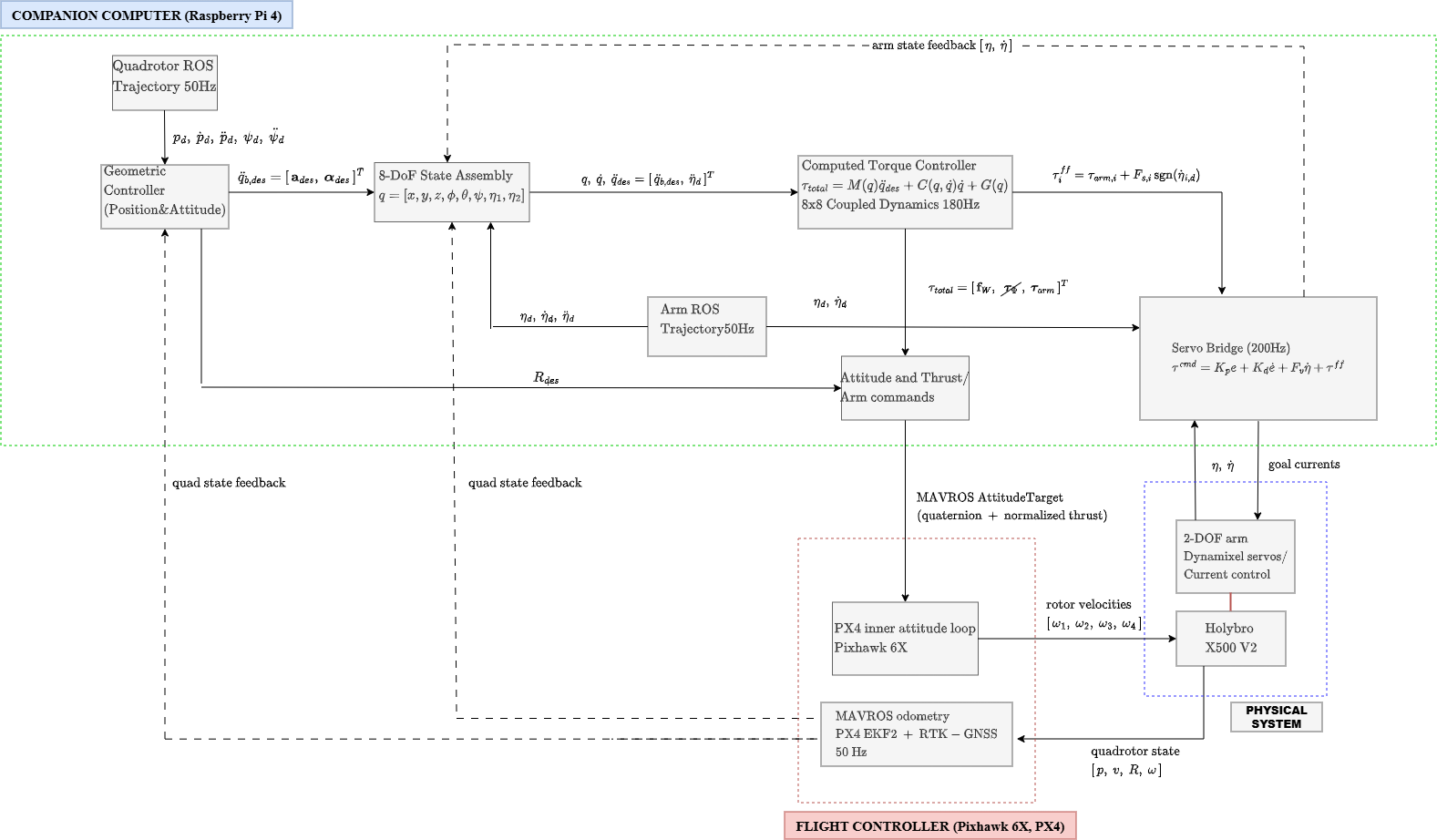}
\caption{Hybrid geometric computed torque control architecture on the flight platform}
\label{fig:architecture}
\end{figure*}

The control architecture is the hybrid geometric computed torque strategy of~\cite{25}; the geometric $SE(3)$ controller~\cite{18} computes the desired accelerations from the tracking errors, and the fully coupled 8-DoF E-L inverse dynamics converts them into generalized forces. The key modification with respect to~\cite{25} concerns the quadrotor actuation interface; whereas the RotorS implementation maps the generalized forces directly to rotor speeds
through a control allocation matrix, the present implementation commands the vehicle through the MAVROS \texttt{AttitudeTarget} interface, delegating low-level attitude stabilization and motor mixing to the PX4 inner attitude loop. The arm joint torques bypass the flight stack entirely. The same ROS package runs in both validation steps; two modifications adapt it from the simulation to the physical platform. First, the arm is actuated by physical servos rather than by simulated effort interfaces; the joint feedback loop is closed locally in a servo bridge, identically for both controllers, and the computed torque law contributes only feedforward torque on the arm channels (Section~\ref{sec:arm_bridge}). Second, the simulation damping compensation is replaced by the compensation of the identified Coulomb--viscous friction model
(Section~\ref{sec:setup}). Fig.~\ref{fig:architecture} presents the
control architecture.

\subsection{Geometric Controller}
\label{sec:geometric}

The geometric controller follows the approach of~\cite{25,18}, providing singularity-free attitude representation and almost-global asymptotic stability. The implementation can be found in~\cite{25}; the key equations are repeated here for completeness.

\textit{Position Control}: The desired translational acceleration is computed from position and velocity tracking errors in the world frame:
\begin{equation}
\mathbf{a}_d = \frac{1}{m_{\mathrm{total}}}
\bigl(\mathbf{K}_p (\mathbf{p} - \mathbf{p}_d) +
\mathbf{K}_v (\mathbf{R}\mathbf{v} - \dot{\mathbf{p}}_d)
\bigr) - g\mathbf{e}_3 - \ddot{\mathbf{p}}_d
\label{eq:desired_acceleration}
\end{equation}
where $\mathbf{K}_p, \mathbf{K}_v \in \mathbb{R}^{3\times3}$ are positive definite gain matrices, $\mathbf{R}\in SO(3)$ is the body-to-world rotation, $\mathbf{v}$ is the body-frame velocity, $\ddot{\mathbf{p}}_d$ is the feedforward acceleration, and $m_{\mathrm{total}} = m_{\mathrm{quad}} + m_1 + m_2 + m_{\mathrm{ee}}$ is the total system mass.

\textit{Attitude Control}: The desired rotation matrix $\mathbf{R}_d \in SO(3)$ is constructed from the desired thrust direction and heading~\cite{18}. The attitude error is:
\begin{equation}
\mathbf{E}_R = \frac{1}{2}(\mathbf{R}_d^\top\mathbf{R} -
\mathbf{R}^\top\mathbf{R}_d)
\label{eq:attitude_error}
\end{equation}
from which the error vector $\mathbf{e}_R \in \mathbb{R}^3$ is extracted via the vee map. The angular velocity error is
$\mathbf{e}_\omega = \boldsymbol{\omega} -
\mathbf{R}^\top\mathbf{R}_d\boldsymbol{\omega}_d$. The angular acceleration command is:
\begin{equation}
\boldsymbol{\alpha}_d =
-\mathbf{K}_R^{\mathrm{norm}} \mathbf{e}_R -
\mathbf{K}_\omega^{\mathrm{norm}} \mathbf{e}_\omega
\label{eq:angular_acceleration}
\end{equation}
where $\mathbf{K}_R^{\mathrm{norm}} =
\mathbf{K}_R^\top \mathbf{I}^{-1}$ and
$\mathbf{K}_\omega^{\mathrm{norm}} =
\mathbf{K}_\omega^\top \mathbf{I}^{-1}$ are inertia-normalized gains.
The outputs $\mathbf{a}_d$ and $\boldsymbol{\alpha}_d$ serve as reference accelerations for the computed torque controller.

\subsection{Computed Torque Controller}
\label{sec:ct}

The computed torque controller implements the unified 8-DoF E-L inverse dynamics to generate model-consistent control inputs. The derivation can be found in~\cite{25}; the control law is:
\begin{equation}
\boldsymbol{\tau}_{\mathrm{total}} =
\mathbf{M}(\mathbf{q})\ddot{\mathbf{q}}_{\mathrm{des}} +
\mathbf{C}(\mathbf{q},\dot{\mathbf{q}})\dot{\mathbf{q}} +
\mathbf{G}(\mathbf{q})
\label{eq:ct_law}
\end{equation}
where $\ddot{\mathbf{q}}_{\mathrm{des}} \in \mathbb{R}^8$ is the
desired acceleration vector:
\begin{equation}
\ddot{\mathbf{q}}_{\mathrm{des}} =
\begin{bmatrix}
\mathbf{a}_{d} + g\mathbf{e}_3 \\
\ddot{\boldsymbol{\Phi}}_{d} \\
\ddot{\boldsymbol{\eta}}_{d}
\end{bmatrix}
\label{eq:qddot_des}
\end{equation}
where $\mathbf{a}_{d} + g\mathbf{e}_3$ accounts for the gravity term subtracted in~\eqref{eq:desired_acceleration} before passing to the EL model, which handles gravity compensation internally through $\mathbf{G}(\mathbf{q})$, and $\ddot{\boldsymbol{\Phi}}_{d}$ is the desired Euler angular acceleration converted from the body angular acceleration command via $\ddot{\boldsymbol{\Phi}} =
Q^{-1}(\dot{\boldsymbol{\omega}}_d - \dot{Q}\dot{\boldsymbol{\Phi}})$. The arm inputs $\ddot{\boldsymbol{\eta}}_{d}$ differ in simulation/hardware setup. In the simulation, the desired joint accelerations are generated by the acceleration-level joint PD law of~\cite{25} acting inside~\eqref{eq:qddot_des}. On the flight platform, the simulated effort interfaces are not available and the arm is actuated by physical servos; the joint feedback loop therefore had to be closed locally, in a servo bridge shared by both controllers (Section~\ref{sec:arm_bridge}), and the arm inputs reduce to the reference joint accelerations alone; the arm side of the computed torque law becomes a pure model feedforward.

The generalized force vector
$\boldsymbol{\tau}_{\mathrm{total}} \in \mathbb{R}^8$ is partitioned as:
\begin{equation}
\boldsymbol{\tau}_{\mathrm{total}} =
\begin{bmatrix}
\mathbf{f}_W \\
\boldsymbol{\tau}_\Phi \\
\boldsymbol{\tau}_{\mathrm{arm}}
\end{bmatrix}
\label{eq:tau_partition}
\end{equation}
where $\mathbf{f}_W \in \mathbb{R}^3$ is the virtual inertial-frame force, $\boldsymbol{\tau}_\Phi \in \mathbb{R}^3$ is the generalized rotational force conjugate to $\dot{\boldsymbol{\Phi}}$, and $\boldsymbol{\tau}_{\mathrm{arm}} = [\tau_{\mathrm{arm},1}, \tau_{\mathrm{arm},2}]^\top$ are the arm torques. The virtual force $\mathbf{f}_W$ provides the thrust command (Section~\ref{sec:px4_interface}). On the flight platform, the arm torques are augmented with the identified Coulomb friction term of Section~\ref{sec:setup},
\begin{equation}
\tau_i^{\mathrm{ff}} = \tau_{\mathrm{arm},i} +
F_{s,i}\,\mathrm{sgn}(\dot{\eta}_{i,d}),
\quad i = 1, 2
\label{eq:ct_ff}
\end{equation}
computed on the reference joint velocity (implemented with a smooth approximation of the sign function), and published as the feedforward
of the shared joint loop in the servo bridge (Section~\ref{sec:arm_bridge}). The rotational generalized forces $\boldsymbol{\tau}_\Phi$ are not forwarded to the flight stack; attitude stabilization is delegated to PX4's inner attitude loop via the \texttt{AttitudeTarget} interface, as described in Section~\ref{sec:px4_interface}.

\subsection{PX4 Interface}
\label{sec:px4_interface}

The quadrotor is commanded by publishing attitude setpoints and the
EL-model-derived thrust to PX4's inner attitude loop via the MAVROS
\texttt{AttitudeTarget} interface. This approach preserves the thrust computed from the full-system model while delegating
low-level attitude stabilization and motor mixing to PX4.

\textit{Attitude Setpoint}: The desired attitude quaternion $\mathbf{q}_{\mathrm{des}} \in \mathbb{H}$ is computed from the desired rotation matrix $\mathbf{R}_{\mathrm{des}}$ constructed by the geometric controller from $\mathbf{a}_d$~\cite{18}. The desired heading direction is $\mathbf{b}_{1,d} = [\cos\psi_d, \sin\psi_d, 0]^\top$. The body frame directions are then:
\begin{equation}
\mathbf{b}_{3,d} = -\frac{\mathbf{a}_d}{\|\mathbf{a}_d\|},
\qquad
\mathbf{b}_{2,d} = \frac{\mathbf{b}_{3,d} \times
\mathbf{b}_{1,d}}{\|\mathbf{b}_{3,d} \times
\mathbf{b}_{1,d}\|}
\label{eq:b_directions}
\end{equation}
from which the desired rotation matrix is as
\begin{equation}
\mathbf{R}_{\mathrm{des}} =
\bigl[\,\mathbf{b}_{2,d} \times \mathbf{b}_{3,d},\;
\mathbf{b}_{2,d},\;
\mathbf{b}_{3,d}\,\bigr]
\label{eq:R_des}
\end{equation}
The quaternion $\mathbf{q}_{\mathrm{des}}$ is obtained from $\mathbf{R}_{\mathrm{des}}$ and published as the orientation field of the \texttt{AttitudeTarget} message. The type mask is configured to ignore body rates by setting \texttt{IGNORE\_ROLL\_RATE $|$ IGNORE\_PITCH\_RATE $|$ IGNORE\_YAW\_RATE}, delegating angular rate stabilization entirely to the PX4 inner attitude loop.

\textit{EL-Derived Thrust}: The thrust command is extracted directly from the computed torque generalized force vector. The virtual inertial-frame force $\mathbf{f}_W$ from~\eqref{eq:tau_partition} is projected onto the body z-axis to obtain the required thrust magnitude:
\begin{equation}
F_{\mathrm{thrust}} = -\mathbf{f}_W \cdot
\mathbf{R}\mathbf{e}_3
\label{eq:thrust_extract}
\end{equation}

The $\mathbf{f}_W$ is computed from the full mass matrix $\mathbf{M}(\mathbf{q})$, including the configuration-dependent arm contributions through $\mathbf{M}_{q\eta}$ and $\mathbf{M}_{qq}$; their size on the flight platform is quantified in Section~\ref{sec:case2}. The EL-derived thrust $F_{\mathrm{thrust}}$ (in Newtons) is converted to the normalized $[0,1]$ range required by the \texttt{AttitudeTarget} message~\cite{29} by scaling with respect to the total system weight, using the hover-thrust normalization constant
$T_{\mathrm{hover}} = 0.69$ identified for the simulated platform and kept unchanged in flight; the command is clamped to $[0.05,\ 0.95]$ to prevent motor stall and saturation. The PD baseline commands the thrust of the geometric law, the projection of $m_{\mathrm{total}}\,\mathbf{a}_d$ onto the body z-axis, through the same normalization; the EL-derived thrust~\eqref{eq:thrust_extract} is commanded by the CT controller only. The controller node computes the EL dynamics and publishes the \texttt{AttitudeTarget} message at each cycle of its $200$~Hz loop; trajectory references arrive at $50$~Hz, and the loop rates achieved on the flight computer are reported in Section~\ref{sec:setup}.

The cost of the \texttt{AttitudeTarget} abstraction relative to the direct rotor allocation of~\cite{25} is characterized in the simulation part (Section~\ref{sec:sitl}); the PX4 inner loop partially absorbs the base-side compensation of the coupled model, while the arm side is unaffected, since the joint torques never pass through the flight stack. The flight experiments of
Section~\ref{sec:results} test this prediction on hardware.

\subsection{Arm Joint Control}
\label{sec:arm_bridge}

In the simulation part, the arm actuation follows~\cite{25}; the joint torques are commanded to the simulated ROS effort controllers, with a damping compensation matching the joint damping of the simulated plant~\cite{24}. On the flight platform, the simulated effort interfaces are replaced by the two Dynamixel servos in current-control mode, which required closing the joint loop locally in a servo bridge node on the companion computer. The bridge computes the joint torque command with
\begin{equation}
\tau_i^{\mathrm{cmd}} =
K_{p,i}(\eta_{i,d} - \eta_i) +
K_{d,i}(\dot{\eta}_{i,d} - \dot{\eta}_i) +
F_{v,i}\dot{\eta}_i + \tau_i^{\mathrm{ff}},
\; i = 1, 2
\label{eq:bridge}
\end{equation}
saturates it to the joint torque limits, and converts it to servo current through the manufacturer torque constants. The PD terms and the identified viscous compensation $F_{v,i}\dot{\eta}_i$ are identical for both controllers; the gains, limits, and coefficients are collected in Table~\ref{tab:platform}, and the Joint-1 viscous coefficient is negligible and uncompensated
(Section~\ref{sec:setup}). The two controllers differ only in the feedforward term; under the CT controller it is given by~\eqref{eq:ct_ff}, and under the PD baseline $\tau_i^{\mathrm{ff}} = 0$.

\section{Simulated Experiments}
\label{sec:sitl}

The aerial manipulation system consists of a Holybro X500 V2 quadrotor rigidly attached to a two-link planar arm (rod geometry), as illustrated in Fig.~\ref{fig:configuration}. Simulated experiments are conducted in Gazebo Classic and ROS Noetic in Ubuntu 20.04 with PX4 Software-In-The-Loop (SITL), using PX4 firmware v1.17.0-alpha1 and MAVROS v1.20.1. The MAVROS middleware bridges the ROS controller to PX4 via MAVLink, with attitude setpoints published to \texttt{/mavros/setpoint\_raw/attitude} and odometry feedback received from \texttt{/mavros/local\_position/odom}. PX4's inner attitude and rate loops run the Holybro airframe gains, and PX4 SITL executes in lockstep mode, in which the simulator and the flight stack advance on a shared simulated clock, making each run repeatable independently of host load. Table~\ref{tab:system} presents the system parameters used in all simulated experiments.

The controller implementation uses standard ROS Noetic and MAVROS interfaces, enabling direct deployment on a Raspberry Pi companion computer connected to a Pixhawk flight controller. The implementation deploys directly on a Raspberry Pi companion computer; the two adaptations for the physical platform are described in Section \ref{sec:control}.

\begin{table}[h]
\centering
\caption{System Parameters}
\begin{tabular}{|l|c|c|}
\hline
Parameter & Symbol & Value \\
\hline
Quadrotor mass & $m_q$ & 2.07 kg \\
Link 1 mass & $m_1$ & 0.04 kg \\
Link 2 mass & $m_2$ & 0.04 kg \\
End-effector mass & $m_{ee}$ & 0.01 kg \\
Link 1 length & $L_1$ & 0.15 m \\
Link 2 length & $L_2$ & 0.15 m \\
Link 1 COM distance & $l_{c1}$ & 0.075 m \\
Link 2 COM distance & $l_{c2}$ & 0.075 m \\
Link moment of inertia & $I_{1,yy}, I_{2,yy}$ & $8.0 \times 10^{-4}$ kg$\cdot$m$^2$ \\
Quadrotor inertia & $I_{xx}, I_{yy}$ & 0.02167 kg$\cdot$m$^2$ \\
Quadrotor inertia & $I_{zz}$ & 0.04 kg$\cdot$m$^2$ \\
Motor thrust constant & $k_T$ & $8.549 \times 10^{-6}$ N$\cdot$s$^2$/rad$^2$ \\
Motor moment constant & $k_M$ & 0.016 m \\
Rotor arm length & $d$ & 0.246 m \\
\hline
\end{tabular}
\label{tab:system}
\end{table}

To evaluate the effectiveness of the architecture, simulated experiments (Case 1 and Case 2) are conducted using a sinusoidal arm trajectory that excites the coupling terms of the Euler-Lagrange model. The objective is to assess the impact of dynamic coupling between the quadrotor and the manipulator by comparing the fully coupled EL model with the hybrid CT controller against the geometric controller with a decoupled PD with gravity compensation for the arm. Both configurations share identical physical parameters and operate on the same PX4 SITL platform. For Case~1, position and torque metrics are computed over the full experiment ($t \in [3,28]$~s, including the arm return-to-zero phase), while joint error means are computed over the central $10$~s of the arm trajectory, mirroring the steady-state convention of~\cite{25}; for Case~2, all metrics are computed over $t \in [5,15]$~s, where $t$ is time from trajectory onset, as discussed in
Section~\ref{sec:discussion_cross}.

The CT controller uses the full EL model with quadrotor position gains $\mathbf{K}_p = \mathrm{diag}(12,12,12)$, velocity gains $\mathbf{K}_v = \mathrm{diag}(6,6,7)$, attitude gains $\mathbf{K}_R = \mathrm{diag}(1,1,0.05)$, rate gains $\mathbf{K}_\omega =
\mathrm{diag}(0.4,0.52,0.018)$, and arm acceleration gains $k_{p,1} = 350$, $k_{d,1} = 12$, $k_{p,2} = 150$, $k_{d,2} = 10$. The PD baseline uses the same quadrotor gains with a decoupled arm PD controller with gains $\mathbf{K}_p = \mathrm{diag}(2.0,4.0)$ and $\mathbf{K}_d = \mathrm{diag}(0.03,0.1)$ with gravity compensation and torque limits of $\pm 0.5$~Nm.

The PD arm gains were retuned for the PX4/Gazebo joint interface following the procedure of~\cite{25}; $\mathbf{K}_p$ was increased until incipient oscillation and then reduced by $50\%$, with $\mathbf{K}_d$ set for adequate damping. The CT arm gains are retained from the pole-placement selection of~\cite{25}. The tuning objective for both controllers was minimization of mean joint tracking error subject to quadrotor attitude RMS below $0.06$~rad. Both controllers run at 200~Hz; reference commands are published at 50~Hz.

\begin{table*}[t]
\centering
\caption{Performance metrics comparison: CT vs.\ PD baseline. RotorS results from~\cite{25} ($t \in [10,20]$~s). PX4 SITL Case~1: position and torque metrics over $t \in [3,28]$~s, joint error means over the central $10$~s of the arm trajectory (steady state); Case~2: all metrics over $t \in [5,15]$~s from trajectory onset. Bold: better-performing controller.}
\label{tab:resultssitl}
\setlength{\tabcolsep}{4pt}
\small
\begin{tabular}{|l|cc|cc|cc|cc|}
\hline
 & \multicolumn{4}{c|}{\textbf{Case 1: Hovering + Sinusoidal Arm}}
 & \multicolumn{4}{c|}{\textbf{Case 2: Circular + Simultaneous Arm}} \\
\cmidrule{2-9}
 & \multicolumn{2}{c|}{RotorS~\cite{25}}
 & \multicolumn{2}{c|}{PX4 SITL}
 & \multicolumn{2}{c|}{RotorS~\cite{25}}
 & \multicolumn{2}{c|}{PX4 SITL} \\
\textbf{Metric} & CT & PD & CT & PD & CT & PD & CT & PD \\
\hline
Pos.\ error mean [m]
  & \textbf{0.031} & 0.065
  & \textbf{0.094} & 0.116
  & \textbf{0.035} & 0.053
  & \textbf{0.051} & 0.053 \\
Joint error mean [rad]
  & \textbf{0.036} & 0.049
  & \textbf{0.022} & 0.035
  & \textbf{0.012} & 0.031
  & \textbf{0.020} & 0.023 \\
EE error mean [m]
  & -- & --
  & -- & --
  & \textbf{0.036} & 0.066
  & \textbf{0.053} & 0.056 \\
Pitch RMS [rad]
  & \textbf{0.010} & 0.056
  & 0.015 & \textbf{0.014}
  & \textbf{0.010} & 0.039
  & \textbf{0.021} & 0.023 \\
$\tau_1$ RMS [Nm]
  & \textbf{0.045} & 0.056
  & \textbf{0.047} & 0.056
  & \textbf{0.030} & 0.033
  & \textbf{0.030} & 0.039 \\
$\tau_2$ RMS [Nm]
  & 0.010 & \textbf{0.009}
  & \textbf{0.014} & 0.115
  & \textbf{0.006} & 0.006
  & \textbf{0.007} & 0.111 \\
\hline
\end{tabular}
\end{table*}

\subsection{Case~1: Hovering Quadrotor with Arm Trajectory Tracking}

In this experiment, the quadrotor hovers at $\mathbf{p}_d = (0, 0, 1)$\,m while both joints track sinusoidal references $\theta_{1,d}(t) = 0.3\sin(2\pi \cdot 0.5\, t)$ and $\theta_{2,d}(t) = 0.2\sin(2\pi \cdot 0.5\, t + \pi/2)$, with velocity and acceleration feedforward supplied to the CT controller. The PD controller receives position and velocity references with gravity compensation per joint. The trajectory lasts 15\,s, after which both joints return to zero. This scenario excites the full Coriolis, centrifugal, and inertial coupling between the arm degrees of freedom and the quadrotor body at 0.5\,Hz. The phase offset between the two joints ensures that the combined center of mass traces a closed curve rather than a single arc, stressing the cross-coupling compensation in the EL model.

\begin{figure}[t]
\centering
\includegraphics[width=0.9\columnwidth]{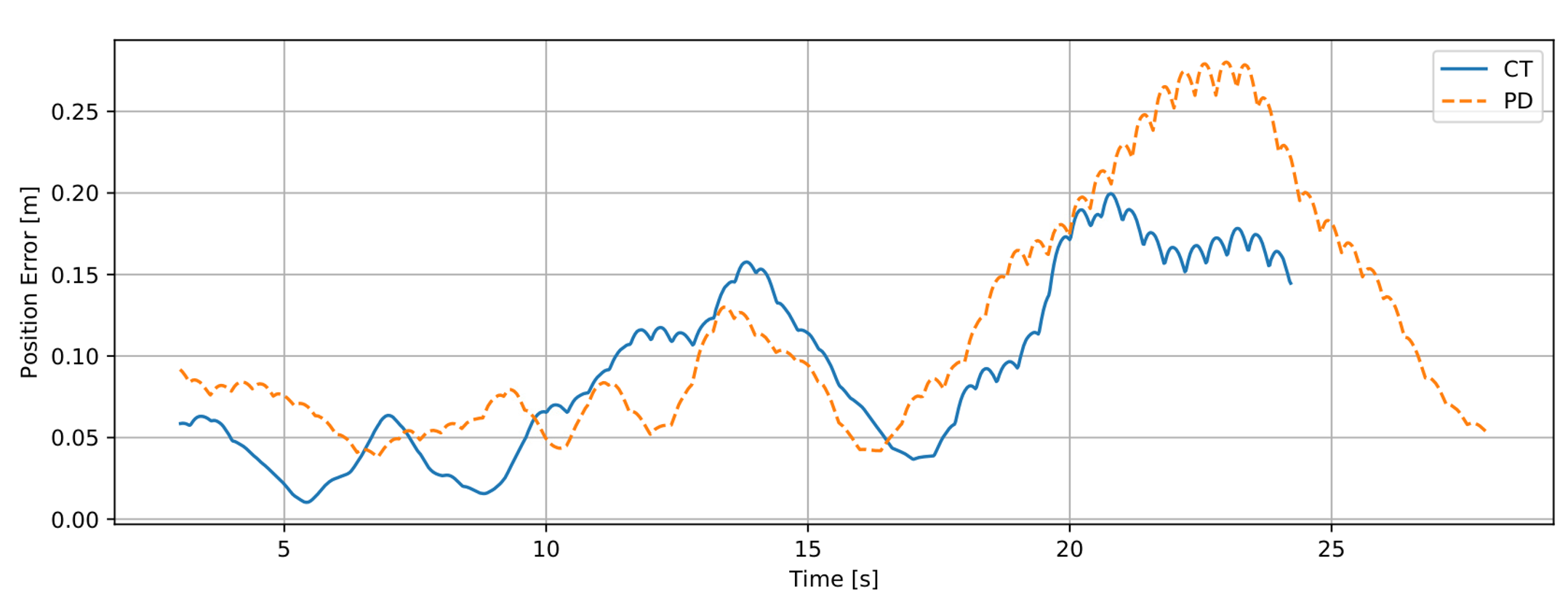}
\caption{Quadrotor position tracking error norm during Case 1 (CT vs.\ PD).}
\label{fig:px4_position}
\end{figure}

Fig.~\ref{fig:px4_position} shows the quadrotor position tracking error norm during Case 1. The CT controller maintains a lower and more consistent error level throughout the experiment, while the PD controller exhibits a gradual drift toward $t \approx 20$\,s before recovering as the arm trajectory completes. The $19\%$ reduction in mean position error ($0.094$~m vs.\ $0.116$~m) and $29\%$ reduction in peak error ($0.200$\,m vs.\ $0.280$\,m) over $t \in [3, 28]$\,s (Table~\ref{tab:resultssitl}) show that the CT position advantage is retained under the PX4 flight stack and Holybro platform dynamics. Under the arm active trajectory, the position error reduction is $14\%$ ($0.069$~m vs.\ $0.081$~m); the full-run figure additionally includes the return-to-zero transient, where PD reaches its $0.280$~m peak.

\begin{figure}[t]
\centering
\includegraphics[width=0.9\columnwidth]{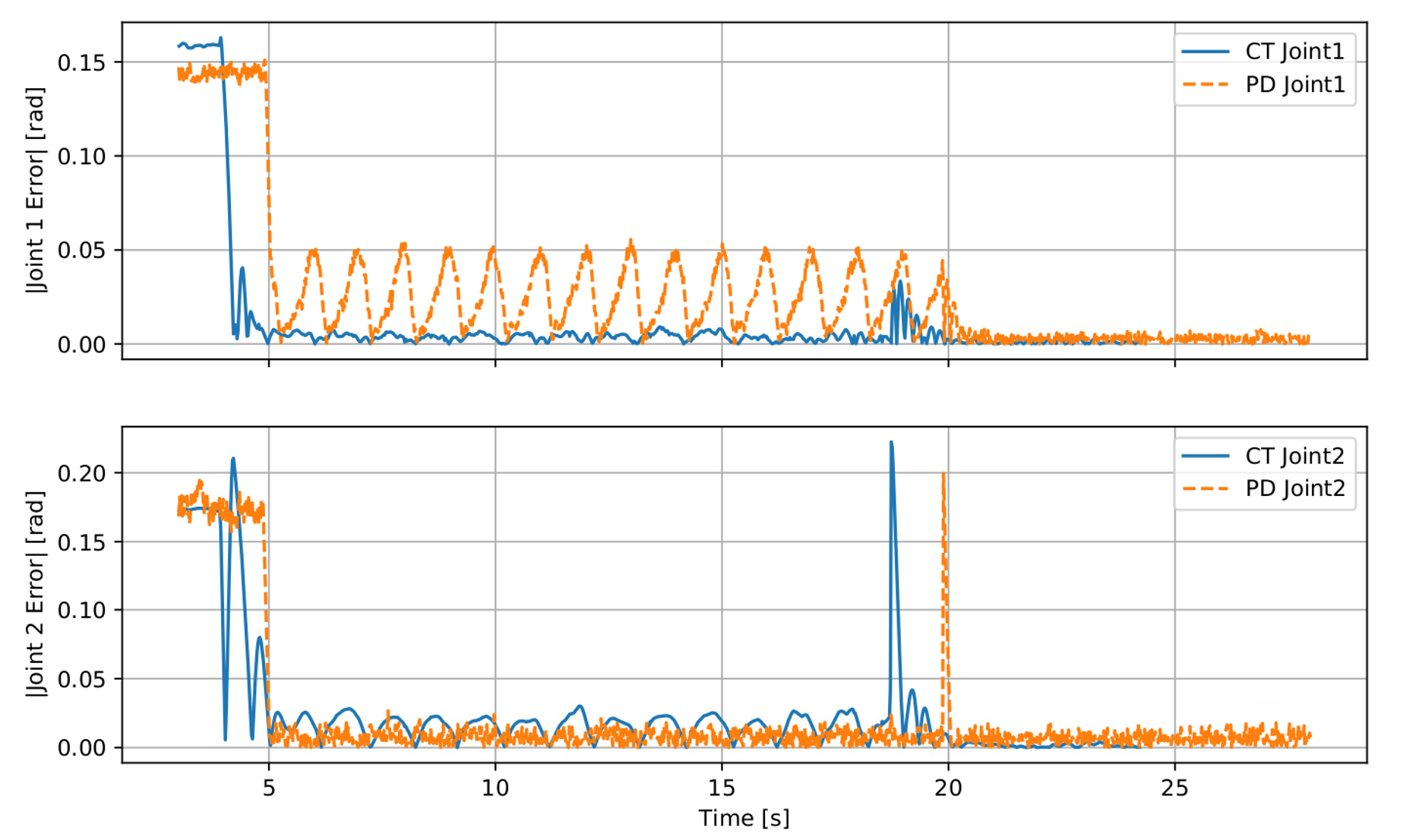}
\caption{Arm joint tracking errors during Case 1 \textit{Top}: Joint~1. \textit{Bottom}: Joint~2. The CT spike at $t \approx 19$\,s is due to trajectory endpoint.}
\label{fig:px4_joints}
\end{figure}

Fig.~\ref{fig:px4_joints} shows the joint tracking errors during Case 1. Joint~1 tracking error is consistently smaller under CT than PD, with CT maintaining near-zero steady-state error, while PD exhibits persistent oscillations at the arm trajectory frequency, consistent with uncompensated Coriolis coupling between the $0.5$\,Hz arm motion and the quadrotor attitude dynamics. Joint~2 performance is comparable between both controllers, with both maintaining errors below $0.03$\,rad during steady state. The CT Joint~2 spike at $t \approx 19$\,s corresponds to the arm trajectory endpoint transition and is present in both controllers. CT achieves a $37\%$ reduction in mean joint error ($0.022$\,rad vs.\ $0.035$\,rad) over the central $10$~s of the arm trajectory (steady state).

\begin{figure}[t]
\centering
\includegraphics[width=0.9\columnwidth]{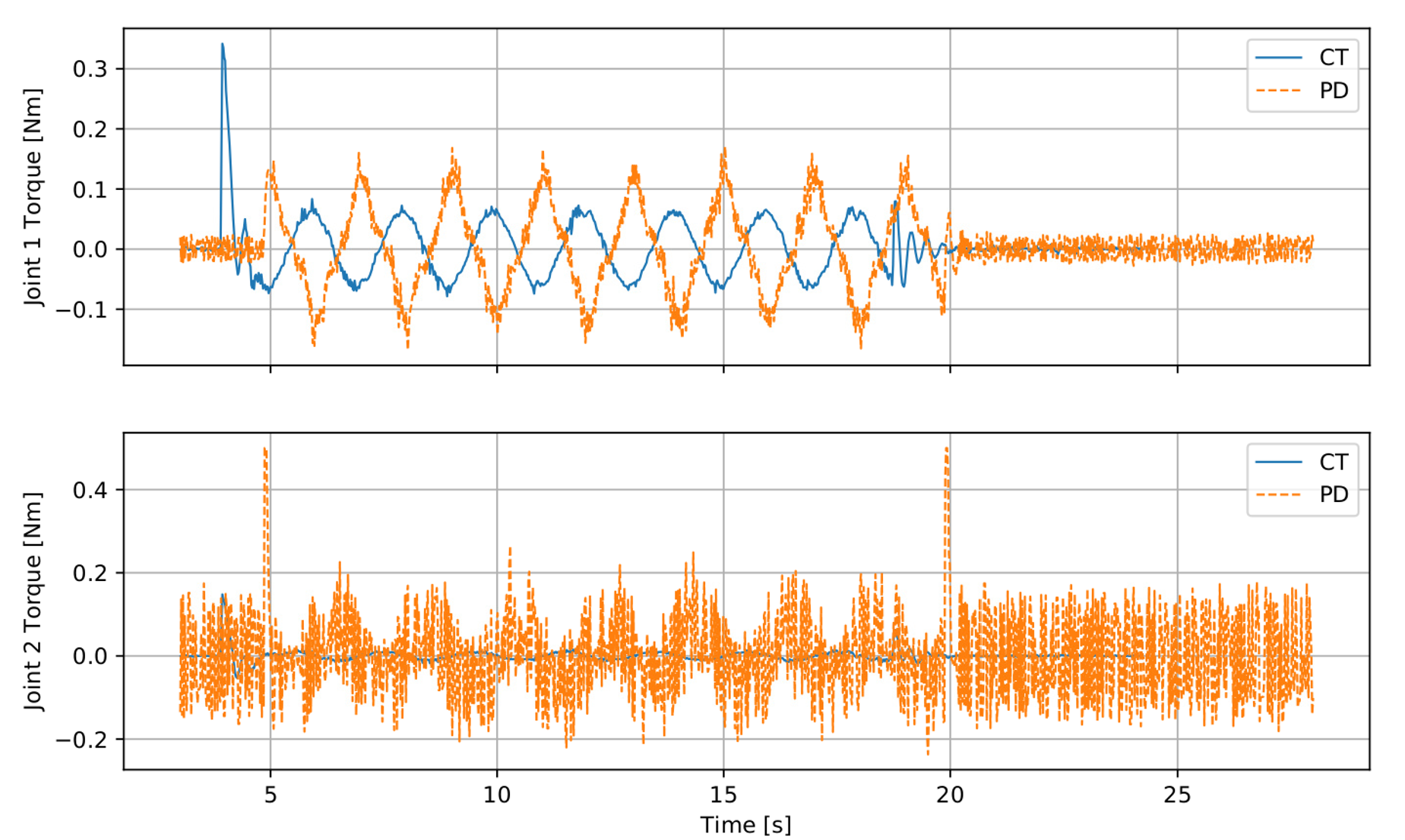}
\caption{Joint torque commands during Case 1. \textit{Top}: Joint~1. \textit{Bottom}: Joint~2.}
\label{fig:px4_torques}
\end{figure}

Fig.~\ref{fig:px4_torques} shows the joint torque commands during Case 1. The CT controller computes Joint~1 torque as smooth sinusoidal commands of amplitude $\approx \pm 0.065$\,Nm, while PD generates oscillatory commands of $\pm 0.10$--$\pm 0.15$\,Nm, a $16\%$ reduction in RMS ($0.047$\,Nm vs.\ $0.056$\,Nm). For Joint~2, CT produces near-zero torque commands (RMS $0.014$\,Nm) throughout, while the PD controller generates high-frequency demands of $\pm 0.15$--$\pm 0.45$\,Nm with periodic large spikes (RMS $0.115$\,Nm), an $88\%$ reduction. This occurs because the coupled inverse dynamics accurately predicts the Joint~2 load through $\mathbf{M}_{\eta\eta}$ and $\mathbf{C}_{\eta\eta}$, pre-compensating the required torque as a feedforward term. The decoupled PD controller must reactively correct Joint~2 errors through high-gain commands. The smooth CT torque profile reduces actuator wear, energy consumption, and saturation risk compared to the reactive PD demands, providing an advantage relevant to hardware implementation.

\subsection{Case~2: Circular Trajectory with Simultaneous Arm Motion}

In this experiment, the quadrotor tracks a circular trajectory of radius $R = 0.3$~m at $0.08$~Hz in the horizontal plane ($z_d = 1.0$~m, $\psi_d = 0$) while both joints simultaneously track sinusoidal references $\theta_{1,d}(t) = 0.2\sin(2\pi \cdot
0.5\,t)$ and $\theta_{2,d}(t) = 0.15\sin(2\pi \cdot 0.5\,t + \pi/2)$, with velocity and acceleration feedforward supplied to the CT controller. A hover phase precedes the trajectory to ensure comparable initial conditions. This scenario combines lateral quadrotor acceleration with simultaneous arm motion, making the inertial coupling terms in the E-L model time-varying and non-negligible. The primary additional metric with respect to Case~1 is the end-effector tracking error in the world frame, capturing the combined effect of quadrotor position, attitude, and arm joint errors on task-space accuracy. Metrics are computed over $t \in [5, 15]$~s, where $t$ is time from trajectory onset; the window excludes the initial convergence transient of the trajectory and ends at its termination ($t \approx 15$~s), before the return-to-origin maneuver.

\begin{figure}[t]
\centering
\includegraphics[width=0.9\columnwidth]{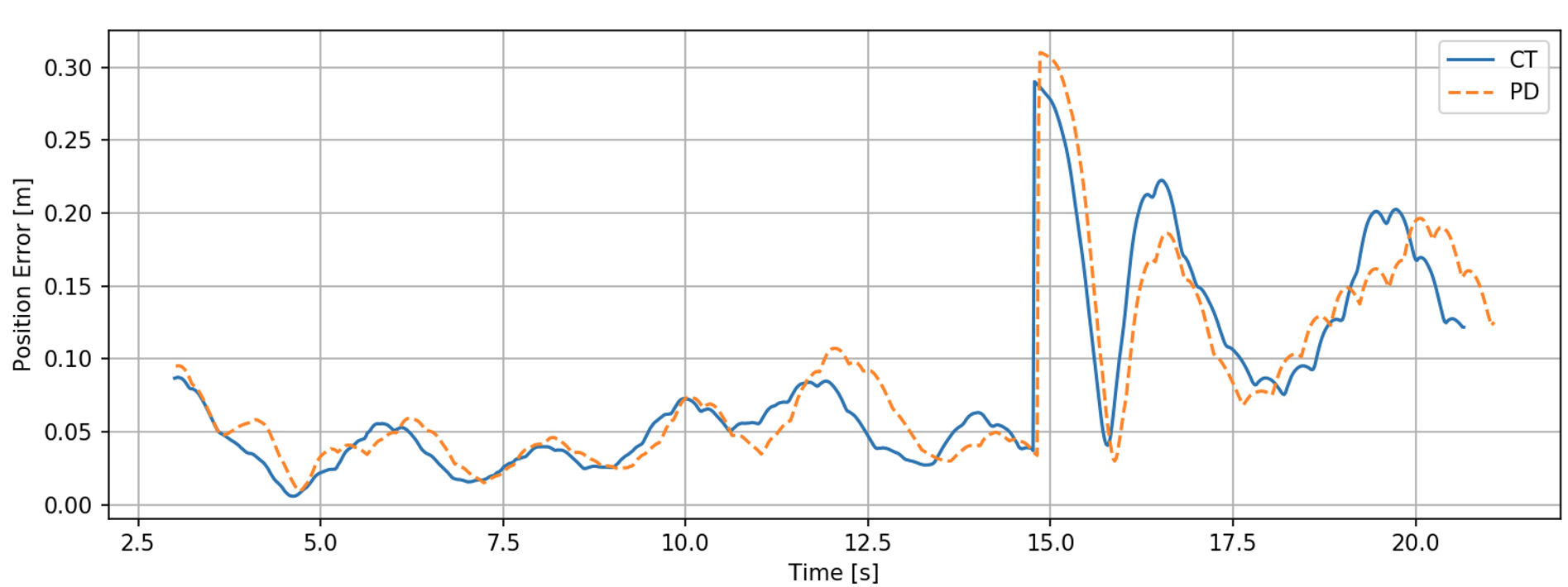}
\caption{Quadrotor position tracking error norm during Case~2.}
\label{fig:px4_case3_pos}
\end{figure}

Fig.~\ref{fig:px4_case3_pos} shows the quadrotor position tracking error norm in Case 2. During the circular trajectory ($t \in [5, 15]$~s), CT maintains a consistently lower
error than PD, achieving a $4\%$ reduction in mean position error ($0.051$~m vs $0.053$~m), see Table \ref{tab:resultssitl}. The improvement is smaller than the $19\%$ reduction observed in the Case~1 scenario, consistent with PX4's inner attitude loop partially absorbing the CT position compensation during the more dynamic circular trajectory. Both controllers exhibit a transient spike at $t \approx 15$~s when the circular trajectory terminates; CT produces a larger initial overshoot due to the coupled inverse dynamics generating a stronger corrective response, while PD converges to hover slightly faster as the decoupled architecture is optimal for static hovering with no arm
motion coupling.

\begin{figure}[t]
\centering
\includegraphics[width=0.9\columnwidth]{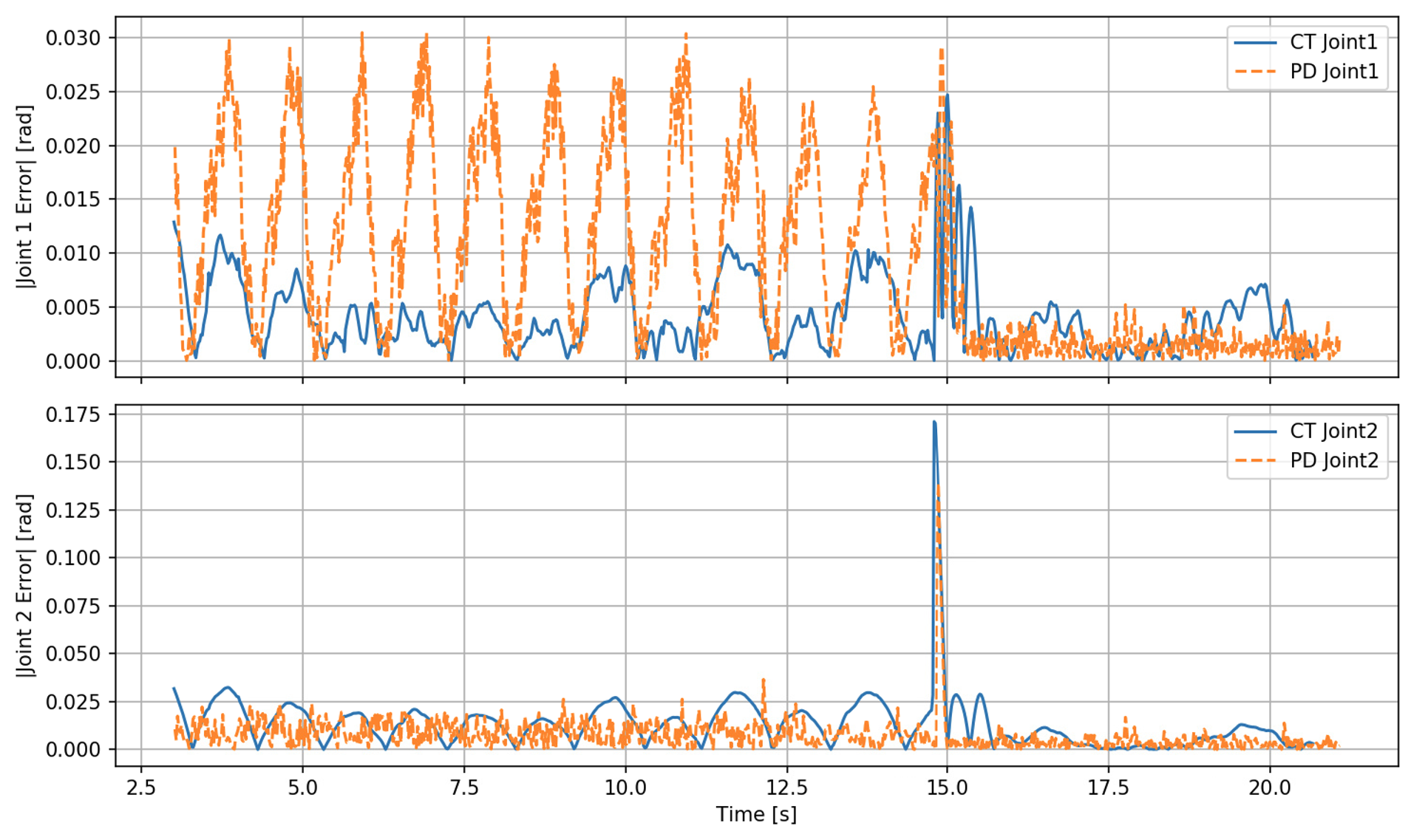}
\caption{Arm joint tracking errors during Case~2. \textit{Top}: Joint~1.
\textit{Bottom}: Joint~2. Spike at $t \approx 15$~s is a trajectory endpoint artifact.}
\label{fig:px4_case3_joints}
\end{figure}

\begin{figure}[t]
\centering
\includegraphics[width=0.9\columnwidth]{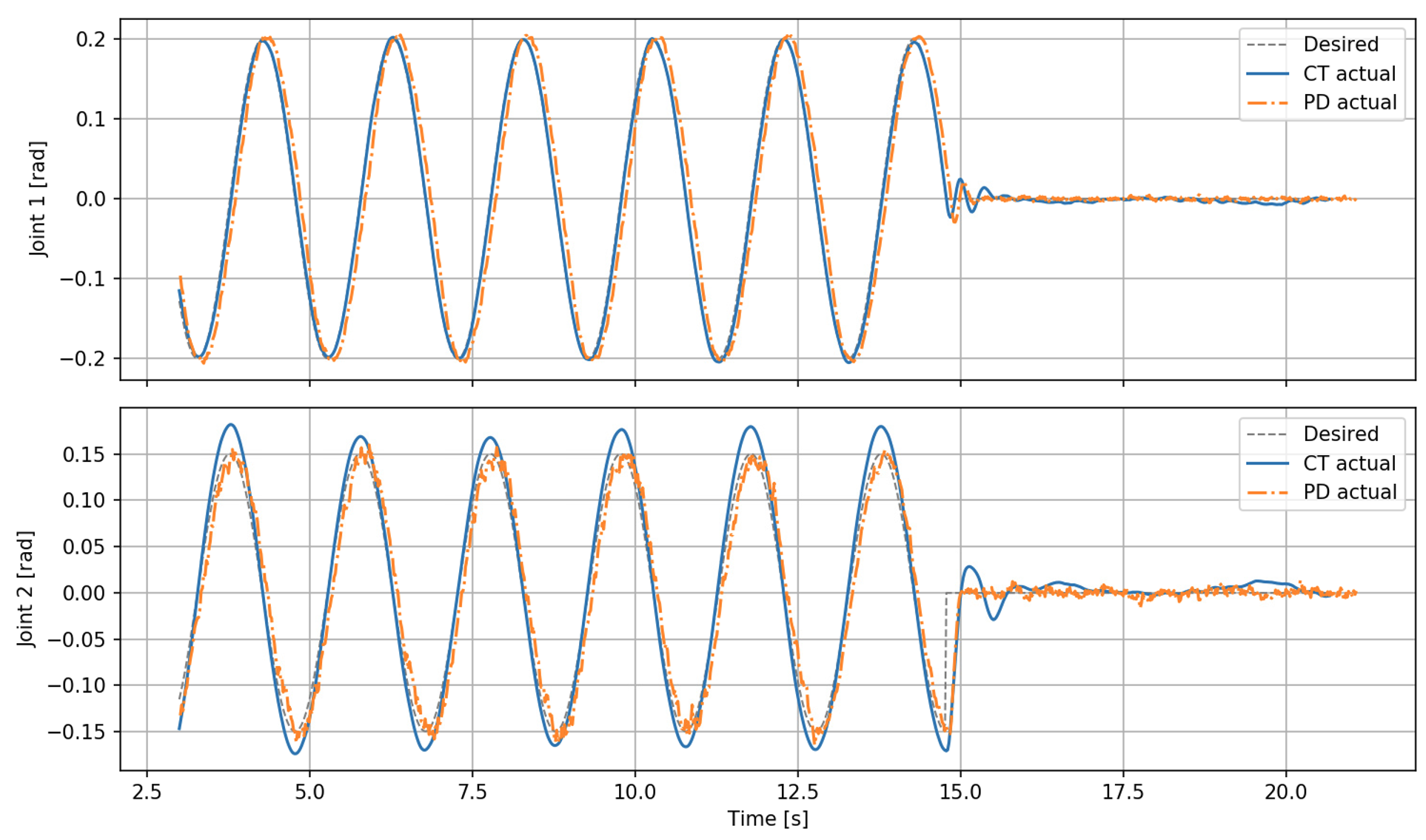}
\caption{Arm joint angles (desired vs actual) during Case~2.
\textit{Top}: Joint~1. \textit{Bottom}: Joint~2.}
\label{fig:px4_case3_angles}
\end{figure}

Fig.~\ref{fig:px4_case3_joints} shows the arm joint tracking errors in Case 2. Joint~1 under CT remains below $0.013$~rad throughout the trajectory, while PD exhibits periodic peaks of $0.025$--$0.030$~rad at the arm trajectory frequency ($0.5$~Hz). These periodic peaks reflect a phase lag in the PD controller response --- PD tracks the sinusoid amplitude correctly (as confirmed by Fig.~\ref{fig:px4_case3_angles}) but reacts to errors
reactively after they appear, whereas the CT feedforward acceleration term anticipates the required torque, reducing the phase-lag-induced error peaks. Joint~2 performance is comparable between both controllers, with both maintaining errors below $0.030$~rad during steady state. CT achieves an $11\%$ reduction in mean joint error (CT: $0.020$~rad, PD: $0.023$~rad) over $t \in [5, 15]$~s, consistent with the coupled inverse dynamics pre-compensating the joint loads through $\mathbf{M}_{\eta\eta}$ and $\mathbf{C}_{\eta\eta}$.

Fig.~\ref{fig:px4_case3_angles} shows the joint angle
responses in Case 2. Both controllers track the sinusoidal arm references with correct amplitude throughout the $15$~s trajectory. CT exhibits slightly reduced phase lag compared to PD, particularly on Joint~2, consistent with the feedforward acceleration compensation in the CT law. Both controllers return cleanly to zero after $t = 15$~s.

\begin{figure}[t]
\centering
\includegraphics[width=0.9\columnwidth]{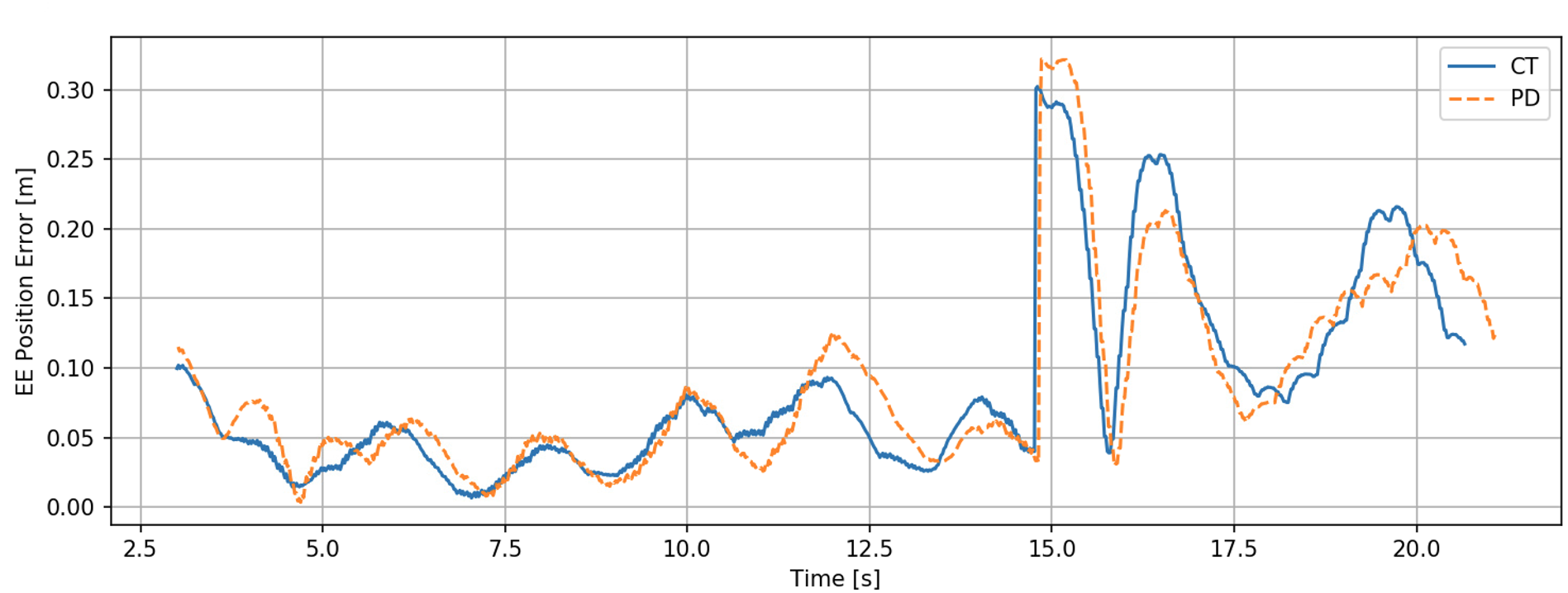}
\caption{End-effector tracking error norm in the world
frame during Case~2.}
\label{fig:px4_case3_ee}
\end{figure}

Fig.~\ref{fig:px4_case3_ee} shows the end-effector tracking error norm in Case 2. During the active trajectory ($t \in [5, 15]$~s), CT maintains a lower EE error than PD with a $5\%$ reduction in mean error ($0.053$~m vs $0.056$~m). The EE error captures the combined effect of quadrotor position error, attitude error, and arm joint tracking error in the world frame.

\begin{figure}[t]
\centering
\includegraphics[width=0.9\columnwidth]{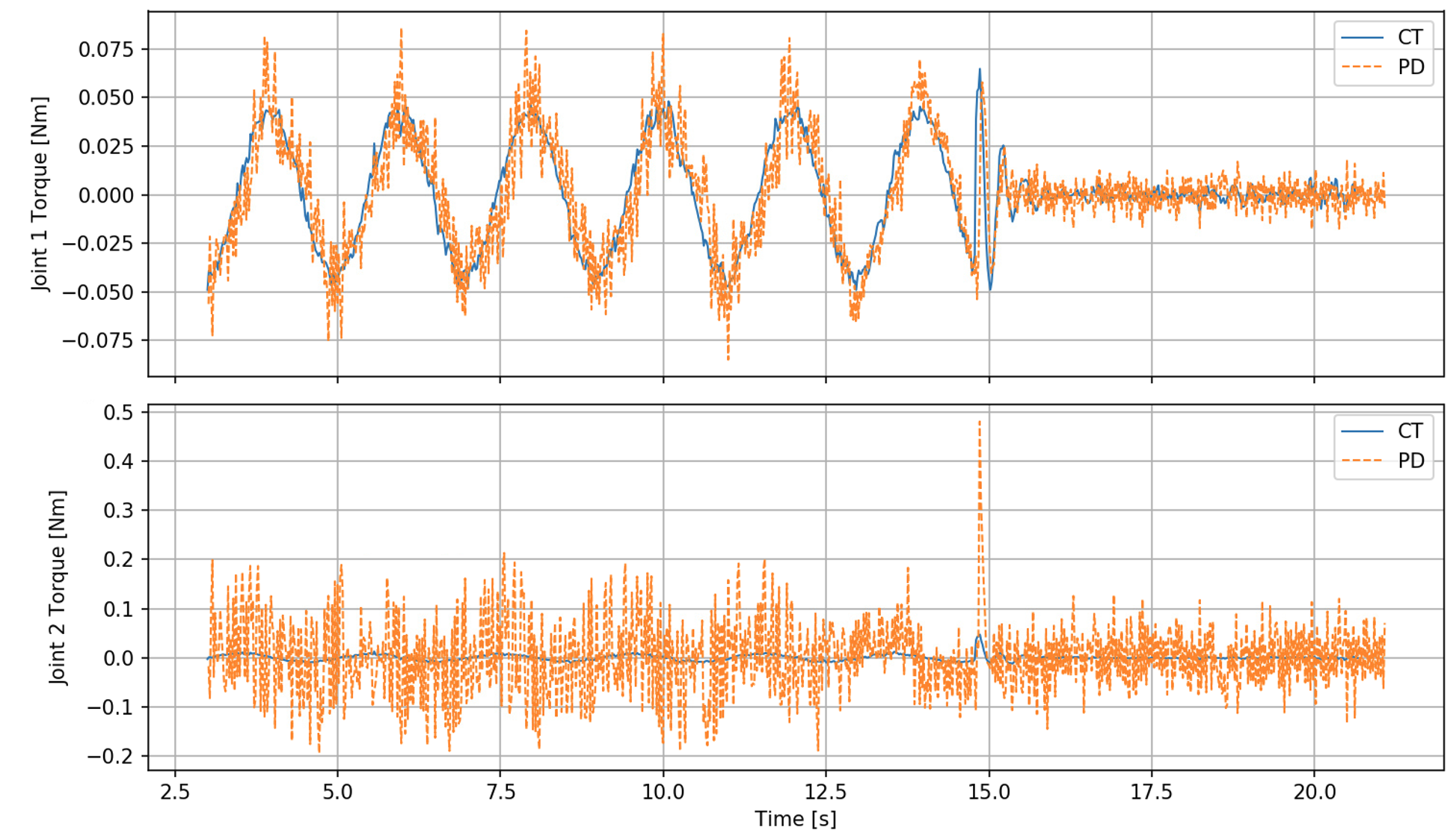}
\caption{Joint torque commands during Case~2. \textit{Top}: Joint~1.
\textit{Bottom}: Joint~2. CT achieves $93\%$ reduction in Joint~2 torque RMS
($0.007$~Nm vs $0.111$~Nm).}
\label{fig:px4_case3_torques}
\end{figure}

Fig.~\ref{fig:px4_case3_torques} shows the joint torque commands during Case 2. The CT controller computes Joint~2 torque commands that are near-zero throughout the experiment (RMS $0.007$~Nm), while the PD controller generates high-frequency demands of $\pm 0.10$--$\pm 0.20$~Nm with spikes exceeding $\pm 0.45$~Nm (RMS $0.111$~Nm), a $93\%$ reduction.
This result is close to the Case~1 result ($88\%$ Tau2 reduction) and confirms that the
coupled inverse dynamics pre-compensation of Joint~2 through $\mathbf{M}_{\eta\eta}$ and $\mathbf{C}_{\eta\eta}$ is robust across both hovering and circular trajectory
scenarios on the PX4 platform. Joint~1 torque RMS is reduced by $23\%$ (CT: $0.030$~Nm, PD: $0.039$~Nm), with CT producing smooth sinusoidal commands while PD generates noisier reactive commands.

\section{Cross-Simulator Comparison}
\label{sec:discussion_cross}

Table~\ref{tab:resultssitl} presents a direct cross-simulator
comparison between the previous work with RotorS \cite{25} and the commercial PX4 SITL implementation for the same two scenarios. Metrics are computed as discussed in Section \ref{sec:sitl}. Observations follow.

\textit{Joint actuator effort}: The Joint~2 torque advantage is the most consistent CT result within PX4 SITL, at $88\%$ in Case~1 ($0.014$~Nm vs.\ $0.115$~Nm) and $93\%$ in Case~2 ($0.007$~Nm vs.\ $0.111$~Nm). In RotorS the two controllers' $\tau_2$ RMS values were comparable ($0.010$~Nm vs.\ $0.009$~Nm; $0.006$~Nm each), so the gap
under PX4 SITL reflects the behavior of the PD baseline retuned for the PX4/Gazebo joint interface; its higher gains act reactively on the noisy $200$~Hz joint-state
feedback and produce broadband torque chatter with periodic spikes approaching the $\pm 0.5$~Nm saturation (Figs.~\ref{fig:px4_torques} and~\ref{fig:px4_case3_torques}), whereas the CT controller predicts the Joint~2 load through the coupled inverse dynamics and issues smooth, near-sinusoidal commands. The fact that PD's $\tau_2$ RMS is nearly unchanged between Case~1 and Case~2 ($0.115$~Nm vs.\ $0.111$~Nm) despite
Case~2's smaller arm amplitudes ($0.20/0.15$~rad vs.\ $0.30/0.20$~rad) confirms that the PD effort is dominated by reactive correction rather than by the commanded trajectory itself.

\textit{Position tracking}: The position tracking improvement is consistently larger in RotorS than in PX4 SITL across both scenarios. In RotorS~\cite{25}, the CT controller achieves $52\%$ position error reduction in the hovering scenario (RotorS Case~2) and $34\%$ in the circular scenario (RotorS Case~3). In PX4 SITL, the corresponding reductions are $19\%$ in Case~1 and $4\%$ in Case~2. This reduction is attributed primarily to the \texttt{AttitudeTarget} interface approach; in RotorS, the CT controller maps computed
generalized forces directly to rotor speeds via the control allocation matrix, providing full authority over the coupled translational dynamics. In PX4 SITL, the quadrotor attitude
setpoint and EL-model-derived thrust are passed to PX4's inner attitude loop, which independently stabilizes the vehicle and partially absorbs the CT position compensation,
particularly for complex trajectories with time-varying coupling directions. This effect is more pronounced in Case~2 (circular trajectory) than in Case~1 (hover), where
the continuously rotating coupling direction prevents the PX4 inner loop from consistently tracking the CT setpoint. A second contributor is the platform change between the two studies; the RotorS validation of~\cite{25} used a $0.716$~kg Hummingbird, whereas the
PX4 experiments use a $2.07$~kg X500-class vehicle, reducing the arm-to-vehicle mass ratio from approximately $13\%$ to $4\%$ and hence the relative magnitude of the coupling disturbance available for the CT controller to reject. The pitch-axis results isolate the interface contribution from this mass effect; in RotorS, CT suppresses pitch RMS by $74$--$82\%$, whereas in PX4 SITL pitch is governed by PX4's cascaded PID in both modes and
the CT pitch advantage largely disappears (Table~\ref{tab:resultssitl}).

\textit{Joint tracking}: In RotorS, the CT controller achieves $27\%$ joint error reduction in Case~2 and $61\%$ in Case~3. In PX4 SITL, Case~1 shows $37\%$ joint reduction, while Case~2 shows a modest $11\%$ difference ($0.020$~rad vs $0.023$~rad). The modest joint difference in PX4 Case~2 is consistent with the position advantage; as the attitude loop absorbs part of the CT compensation, the resulting base attitude errors propagate through the kinematic chain and partially counteract the joint-level improvements.

\textit{Pitch disturbance}: The pitch RMS reduction is larger in RotorS ($82\%$ in Case~2, $74\%$ in Case~3) than in PX4 SITL (Case~1 shows no CT pitch advantage as PD
achieves comparable performance at $0.014$~rad vs CT $0.015$~rad; $8\%$ in Case~2). This is consistent with the \texttt{AttitudeTarget} interface; in RotorS the CT
controller directly commands the rotor speeds to cancel pitch coupling, whereas in PX4 SITL the pitch command is handled by PX4's cascaded PID attitude controller.

\section{Outdoor Flight Experiments and Results}
\label{sec:results}

\subsection{Experimental Setup}
\label{sec:setup}

 The aerial manipulator (Fig.~\ref{fig:configuration2}) is a Holybro X500 v2 quadrotor with a Pixhawk~6X flight controller running PX4 firmware and a two‑link planar arm actuated by two Dynamixel servos in current‑control mode (XM430‑W210 at the base, XC330‑M288 at the elbow), see Table~\ref{tab:platform}. The platform was modified with a custom power-distribution board supplying avionics, servos, and motors, with two 3300 mAh batteries in parallel providing a flight time of $\approx 15$ min; the 2-DOF planar arm is custom-designed and 3D-printed, see Fig. \ref{fig:arm}. The controller model uses $m_q = 2.07$~kg for the vehicle (measured take‑off mass $2.3$~kg; the difference is absorbed by the hover‑thrust normalization of the thrust command, and the thrust values reported below are the model‑commanded thrust). The link centres of mass were measured as $l_{c1} = 0.098$ and $l_{c2} = 0.049$~m and are confirmed by the gravity amplitudes of the identification (see later paragraph). The controller runs on a Raspberry Pi~4 (8~GB) companion computer linked to the flight controller over Ethernet MAVLink; odometry is received at $50$~Hz, the arm loop is closed by the servo bridge at $200$~Hz, and the coupled EL feedforward is computed at $\approx 180$~Hz ($\approx 16\%$ of one core). Base position and velocity are PX4's EKF2 estimate fused with RTK‑GNSS (centimetre‑level positioning); all base metrics are computed on this estimate. The pilot arms, takes off and lands manually and hands the vehicle to OFFBOARD for each run; the controller latches its hover reference at OFFBOARD entry. 

Both controllers share the identical joint loop in the servo bridge --- PD with $K_p = 0.5/0.3$~Nm/rad, $K_d = 0.01/0.05$~Nm\,s/rad, torque limits $\pm 0.25/\pm 0.15$~Nm, and the identified viscous compensation $F_{v,2} = 0.054$~Nm\,s/rad and the identical geometric attitude law and gains of the simulation model. They differ only in the model-based feedforward; the CT controller adds the arm torques of the coupled EL law (inertial, Coriolis, gravity and coupling terms) plus the identified Coulomb term, described in later paragraph, to the joint command, and commands the EL-derived thrust; the baseline commands the joint PD alone and the thrust of the geometric law. If the feedforward stream stalls, the bridge reverts to PD-only within $0.5$~s (verified on the bench). Every measured difference is therefore attributable to the model terms.

All flights took place on one day at the same site (near the University of Denver) in $9$~mph sustained wind with gusts to $15$~mph. Cases~1 and~3 were flown twice per controller (CT block, then PD block); the Case~2 pair was flown two minutes apart on the same battery. The controller identity of every run is verified from the recorded topics (only the CT controller publishes joint feedforward commands), and the base metrics use only samples in which the autopilot was in OFFBOARD mode; one PD run left OFFBOARD early (Table~\ref{tab:results}).

Bench tests before the flights showed that in lightweight arms, such as this, the joint torque effort is dominated by the friction of the geared servos rather than by link inertia or gravity. This friction must be explicitly compensated in the current (torque) control mode used here, since the commanded torque acts directly against it; in position control mode, the servo's internal high-rate position loop overcomes friction implicitly, at the cost of losing direct torque authority. To quantify the friction the feedforward must counteract in each joint, each joint was driven on the bench through two slow cycles ($0.03$~rad/s) and constant-speed sweeps at $0.10$--$0.70$~rad/s in both directions \cite{33}, and the measured torque was fitted (least squares) to the standard gravity–Coulomb–viscous model $\tau_{}= g(q) + F_{v}\dot q + F_{s}\mathrm{sgn}(\dot q)$, with $g(q) = m g l_c \sin q$  ~\cite{19} (fit RMS $0.0008$~Nm on Joint~2). The fit gave $F_{s,1} = 0.018$ static ($0.014$ kinetic, the value used) and $F_{s,2}= 0.020$~Nm. The viscous term of Joint 1 was negligible ($F_{v,1} = 0.009$~Nm\,s/rad, left uncompensated), but $F_{v,2} = 0.054$~Nm\,s/rad — $2.7$ times the simulation value ($0.02$) — which was the main cause of the Joint-2 amplitude loss seen on the bench. The gravity terms gave $l_{c1} = 0.098$ m and $l_{c2} = 0.051$~m; the larger $l_{c1}$ reflects the elbow servo mass at the end of link 1. The flown controller model used the nominal mid‑link value $l_c = L/2 = 0.075$~m, which under‑estimates the Joint‑1 gravity term by $\approx 8\%$ ($\le 0.005$~Nm) and changes the Joint‑2 gravity term by $\le 0.002$~Nm — an order of magnitude below the identified friction terms, and a model error carried by the CT feedforward alone, see Table~\ref{tab:platform}. Table~\ref{tab:platform} collects all parameters.

\begin{table}[t]
\centering
\caption{Platform and controller parameters (m = measured, i = identified,
c = controller model).}
\label{tab:platform}
\footnotesize
\setlength{\tabcolsep}{4pt}
\begin{tabular}{|l|l|}
\hline
Vehicle mass & $2.3$~kg (m); $2.07$~kg (c) \\
Arm links & $m_{1,2} = 0.042/0.012$~kg (m); $L_{1,2} = 0.15$~m \\
Link COM & $l_{c1,2} = 0.098/0.051$~m (i); $0.075$~m (c) \\
Coulomb friction & $F_{s,1} = 0.018$ ($0.014$ used), $F_{s,2} = 0.020$~Nm (i) \\
Viscous friction & $F_{v,1}= 0.009$ (uncomp.), $F_{v,2}= 0.054$~Nm\,s/rad (i) \\
Joint PD (shared) & $K_p = 0.5/0.3$~Nm/rad, $K_d = 0.01/0.05$~Nm\,s/rad \\
Torque limits & $\pm 0.25$ / $\pm 0.15$~Nm \\
Loop rates & bridge $200$~Hz, CT $\approx 180$~Hz, odometry $50$~Hz \\
\hline
\end{tabular}
\end{table}

\subsection{Metrics}
\label{sec:metrics}

All metrics are computed from the recorded flight data using a single analysis script. The joint metrics are computed over the active arm-trajectory window (from $0.5$~s before the first commanded arm motion to $2$~s after the last; in Cases~1 and~2 the arm reference begins with the motion, and the window starts at its first sample). Base metrics are computed over the interval in which a base trajectory is commanded (from the first to the last base setpoint), using only samples in which the autopilot was in OFFBOARD mode. In Case~1 no base motion is commanded, so the base metric is the displacement of the vehicle from its settled hover point during the arm trajectory. The desired and actual values are aligned on a common timeline for direct comparison.

As in~\cite{25}, tracking errors are reported as mean absolute errors and torques as RMS; the RMSE is reported alongside the mean because the two together distinguish sustained from transient error. A sustained error present in every cycle (such as an amplitude deficit) raises the mean, whereas brief large transients raise the RMSE. Reporting both therefore shows not only how large the error is but what kind of error it is.

The joint amplitude of a run is the peak‑to‑peak excursion of the measured joint, as a percentage of the commanded peak‑to‑peak ($0.6$~rad for Joint~1, $0.4$~rad for Joint~2). Table~\ref{tab:results} collects the results; Cases~1 and~3 are averages over both flown pairs, Case~2 is the single pair. In all figures the desired trajectory is dashed grey, CT is solid blue, and PD is solid orange, with both controllers on shared axes and scales.

\begin{table*}[t]
\centering
\caption{Performance metrics comparison: CT vs.\ PD baseline (hardware
flight experiments). Cases~1 and~3
are averages over both flown pairs; Case~2 is the single pair. Bold indicates the better-performing controller;
the amplitude and torque rows are descriptive; amplitude = peak-to-peak
excursion of the measured joint relative to the command. EE =
end-effector (planar forward kinematics).}
\label{tab:results}
\setlength{\tabcolsep}{5pt}
\small
\begin{tabular}{|l|cc|cc|cc|}
\hline
 & \multicolumn{2}{c|}{\textbf{Case 1: Hover + Arm}}
 & \multicolumn{2}{c|}{\textbf{Case 2: Surge + Arm}}
 & \multicolumn{2}{c|}{\textbf{Case 3: Helix + Arm}} \\
\textbf{Metric} & CT & PD & CT & PD & CT & PD \\
\hline
Joint~1 error RMSE [rad]
  & \textbf{0.030} & 0.040
  & \textbf{0.034} & 0.038
  & \textbf{0.037} & 0.039 \\
Joint~2 error RMSE [rad]
  & \textbf{0.036} & 0.052
  & \textbf{0.031} & 0.043
  & \textbf{0.020} & 0.046 \\
Joint~2 error mean [rad]
  & \textbf{0.021} & 0.048
  & \textbf{0.019} & 0.036
  & \textbf{0.012} & 0.042 \\
Joint error norm RMSE [rad]
  & \textbf{0.047} & 0.066
  & \textbf{0.046} & 0.057
  & \textbf{0.042} & 0.060 \\
Joint error norm mean [rad]
  & \textbf{0.033} & 0.062
  & \textbf{0.034} & 0.052
  & \textbf{0.031} & 0.057 \\
Joint~2 amplitude [\% of cmd.]
  & 108 & 78
  & 115 & 87
  & 111 & 81 \\
EE error RMSE [mm]
  & \textbf{11.1} & 15.9
  & \textbf{11.6} & 14.2
  & \textbf{11.2} & 14.8 \\
EE error mean [mm]
  & \textbf{6.9} & 13.1
  & \textbf{7.6} & 11.4
  & \textbf{7.5} & 12.0 \\
$\tau_1$ RMS [Nm]
  & 0.024 & 0.020
  & 0.023 & 0.020
  & 0.024 & 0.020 \\
$\tau_2$ RMS [Nm]
  & 0.040 & 0.033
  & 0.037 & 0.030
  & 0.040 & 0.032 \\
Base $\|e\|$ RMSE [m]
  & 0.055 & \textbf{0.032}
  & \textbf{0.087} & 0.099$^{\dagger}$
  & 0.207$^{\ddagger}$ & \textbf{0.190}$^{\ddagger}$ \\
Base $\|e\|$ mean [m]
  & 0.050 & \textbf{0.029}
  & \textbf{0.082} & 0.094$^{\dagger}$
  & \textbf{0.121}$^{\ddagger}$ & 0.131$^{\ddagger}$ \\
\hline
\multicolumn{7}{l}{\footnotesize $^{\dagger}$~Run left OFFBOARD at
$24.2$~s ($81\%$ of the command window; staged low-battery failsafe)} \\
\multicolumn{7}{l}{\footnotesize $^{\ddagger}$~Base values from pair~1
only; the pair-2 CT run is excluded for a vehicle-side altitude anomaly
(its arm data are retained).} \\
\end{tabular}
\end{table*}

\subsection{Case~1: Hovering Quadrotor with Arm Trajectory Tracking}
\label{sec:case1}

\begin{figure}[t]
\centering
\includegraphics[width=0.9\columnwidth]{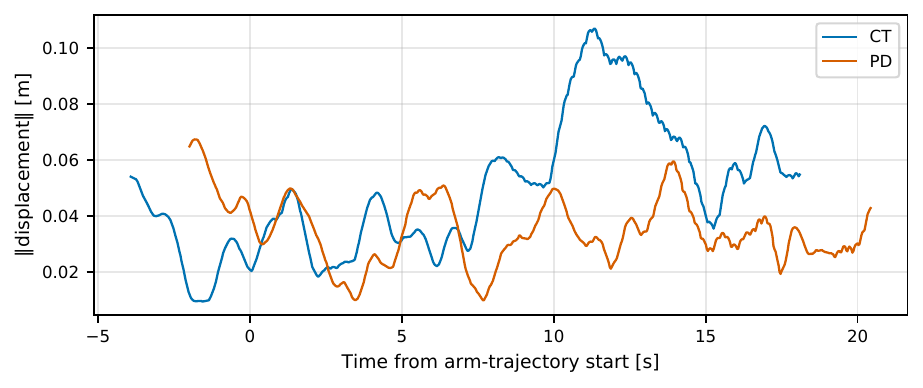}
\caption{Quadrotor displacement from the settled hover point during the Case~1 arm trajectory. The RMS displacement is $\approx 6$~cm or below under both controllers (RMSE for the run shown: CT $0.059$~m, PD $0.036$~m).}
\label{fig:case1_hover}
\end{figure}

In this experiment, the quadrotor holds the hover position captured at
OFFBOARD entry while both joints track the sinusoidal references
\begin{equation}
\begin{array}{l}
\eta_{1,d}(t) = 0.3\sin(\omega_a t),\quad
\eta_{2,d}(t) = 0.2\sin(\omega_a t + \pi/2),\\[2pt]
\omega_a = 2\pi\cdot 0.5~\mathrm{rad/s},
\end{array}
\label{eq:arm_traj}
\end{equation}
with velocity and acceleration references supplied to the controller and published at $50$~Hz. The same arm reference is used in all three cases. No base motion is commanded in this case, so the arm-side comparison is not affected by base motion. The coupling is directional; the terms that transmit base acceleration to the arm evaluate to zero here, so the CT arm feedforward reduces to its friction and rigid-body components, and these terms become active in Cases 2 and 3; the reaction of the moving arm on the base is present in every case, including this one, and is measured by the base displacement of Fig.\ref{fig:case1_hover}.

\begin{figure}[t]
\centering
\includegraphics[width=0.9\columnwidth]{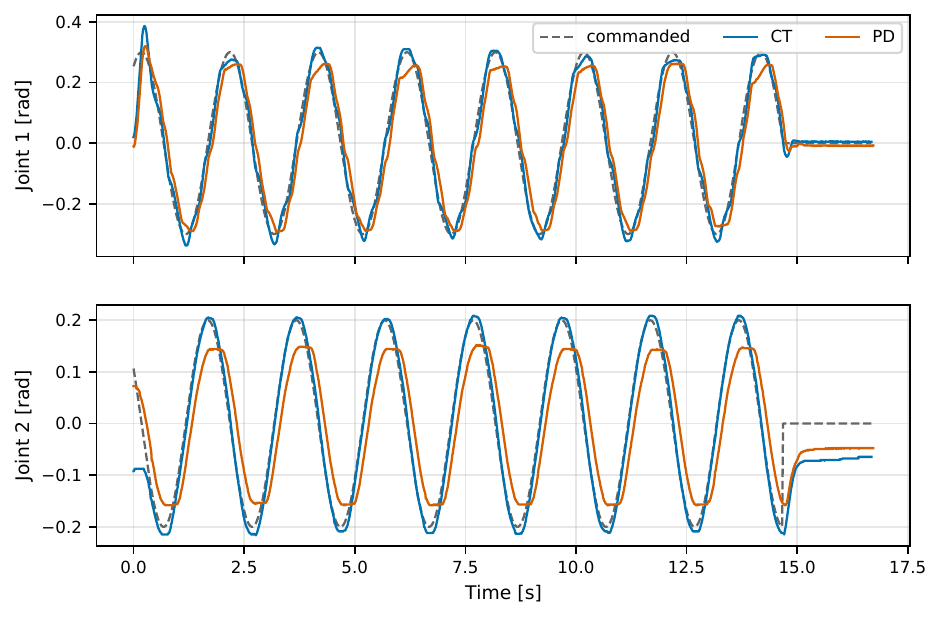}
\caption{Arm joint tracking during Case~1 (flight). \textit{Top}: Joint~1. \textit{Bottom}: Joint~2. Dashed grey: desired trajectory; solid blue: CT; solid orange: PD. PD reaches $77\%$ of the commanded $\pm 0.2$~rad Joint~2 amplitude and CT $106\%$ (values for the pair shown; Table~\ref{tab:results} reports the averages over both pairs).}
\label{fig:case1_joints}
\end{figure}

Fig.~\ref{fig:case1_joints} shows the joint tracking during Case 1. Joint~1 follows the command under both controllers, with a lower error under CT (RMSE $0.030$ vs.\ $0.040$~rad). For Joint~2, the PD controller reaches only $77$--$78\%$ of the commanded $\pm 0.2$~rad amplitude and its response flattens near the command extremes, while the CT controller tracks the full command at $106$--$109\%$ amplitude. 
The PD amplitude deficit is consistent with the identified Coulomb friction; the PD corrective torque is proportional to the position error, and with the identified Coulomb torque of $0.020$~Nm and the shared proportional gain of $0.3$~Nm/rad the joint stops moving once its error falls below $\approx 0.066$~rad (0.020/0.3 $\approx 0.066$~rad). The measured amplitude loss ($\approx 0.045$~rad at each command peak) is comparable to this deadband (between [0, 0.066] rad). The CT controller supplies the model torque (inertia, gravity, and the identified Coulomb term) as a feedforward, regardless of the tracking error, and therefore keeps moving through the friction deadband. The CT amplitude slightly exceeds the command (106–109\%); the friction values were identified on the bench, where the full static friction is present, and may therefore slightly overcompensate in flight, where vibration lowers the effective friction. The two error metrics of Table~\ref{tab:results} reflect the same behavior. On RMSE the Joint~2 difference is $31\%$ (averages $0.036$ vs.\ $0.052$~rad); it is smaller than on the mean error because the RMSE amplifies the large but brief CT transients more than the smaller but sustained PD deficit. The Joint~2 mean error is $58\%$ lower in CT ($0.021$ vs.\ $0.048$~rad), because the PD deficit is present in every cycle whereas the CT error is concentrated in short transients. The same difference between the RMSE and the mean error appears in the following cases. On Joint 1 the CT error is also lower (Table~\ref{tab:results}); the same friction is present there, though smaller (0.018/0.5 $\approx 0.04$~rad). The friction is also visible as small stick–slip steps in the PD trace (Fig.\ref{fig:case1_joints}, top), while the CT trace remains smooth.

\subsection{Case~2: Longitudinal Surge with Simultaneous Arm Motion}
\label{sec:case2}

In this experiment, the quadrotor tracks a longitudinal surge,
\begin{equation}
x_d(t) = x_0 +\,A_s\sin(2\pi f_s t),
\label{eq:surge}
\end{equation}
with $A_s = 1$~m, $f_s = 0.15$~Hz, while the arm tracks the sinusoidal references~(\ref{eq:arm_traj}). The commanded amplitude is increased linearly from zero to $A_s$ during the first $5$~s of the $30$-s command window and decreased back to zero during the last $5$~s, so the base reference starts and ends at the hover point without a step. This is the first scenario in which base acceleration is commanded, so the base--arm coupling terms of the EL model become visible. The CT and PD runs were flown two minutes apart on the same battery pack and in the same wind, providing a directly comparable pair.

\begin{figure}[t]
\centering
\includegraphics[width=0.9\columnwidth]{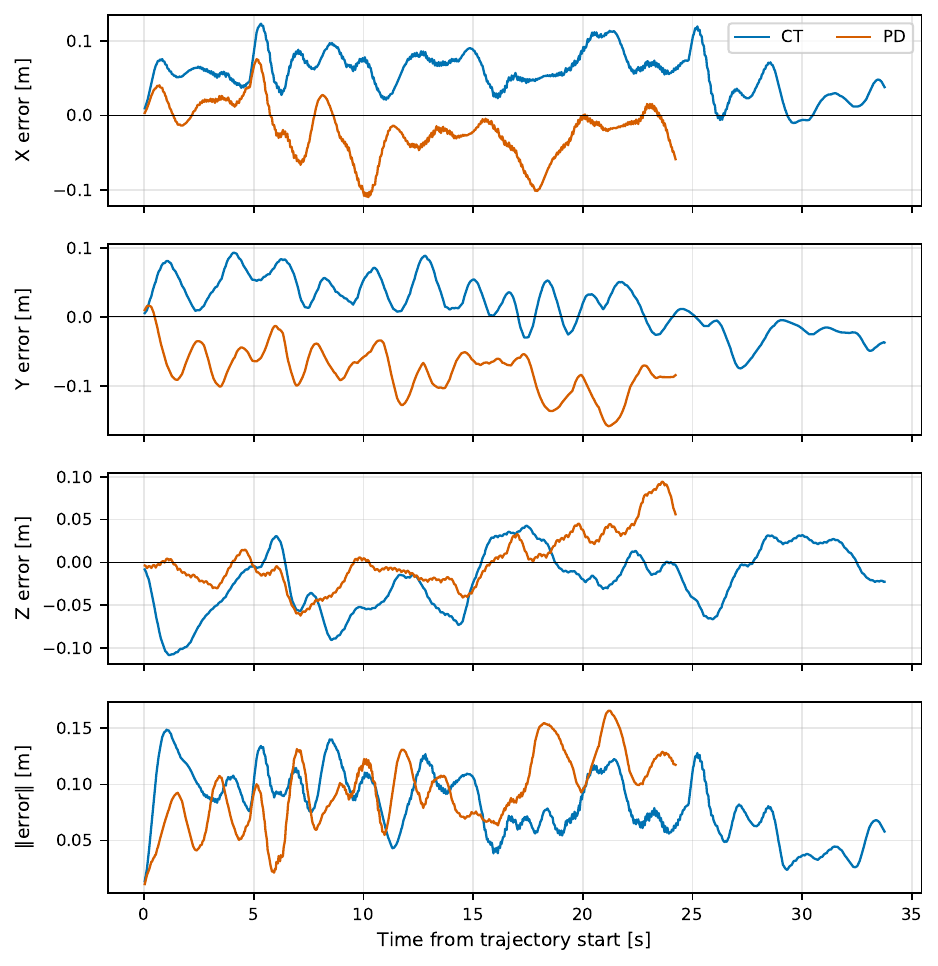}
\caption{Quadrotor tracking error during Case~2, per axis and norm, OFFBOARD windows only. CT completes the full $4.5$ cycles with a maximum error of $0.15$~m (norm RMSE $0.087$~m); PD tracks comparably ($0.099$~m) until its low-battery failsafe exit at $24.2$~s, where its
traces end.}
\label{fig:case2_base}
\end{figure}

Fig.~\ref{fig:case2_base} shows the base tracking error during Case 2. The CT controller completed the full $4.5$ commanded cycles ($30$~s) with a maximum position error of $0.15$~m and a norm RMSE of $0.087$~m. The PD controller tracked comparably (norm RMSE $0.099$~m) but left OFFBOARD at $24.2$~s, $81\%$ of the way through the command window, when the autopilot triggered its staged low-battery failsafe (hold, then return-to-launch); the recorded transmitter channels show no switch flip and no stick movement at the exit, so it was not a pilot takeover. All PD base metrics are therefore computed, and the figure drawn, up to that exit only. Over the overlapping window the base tracking of the two controllers is comparable, with the per-axis results split; X favors PD ($0.041$ vs.\ $0.063$~m) and Y favors CT ($0.042$ vs.\ $0.084$~m).

\begin{figure}[t]
\centering
\includegraphics[width=0.9\columnwidth]{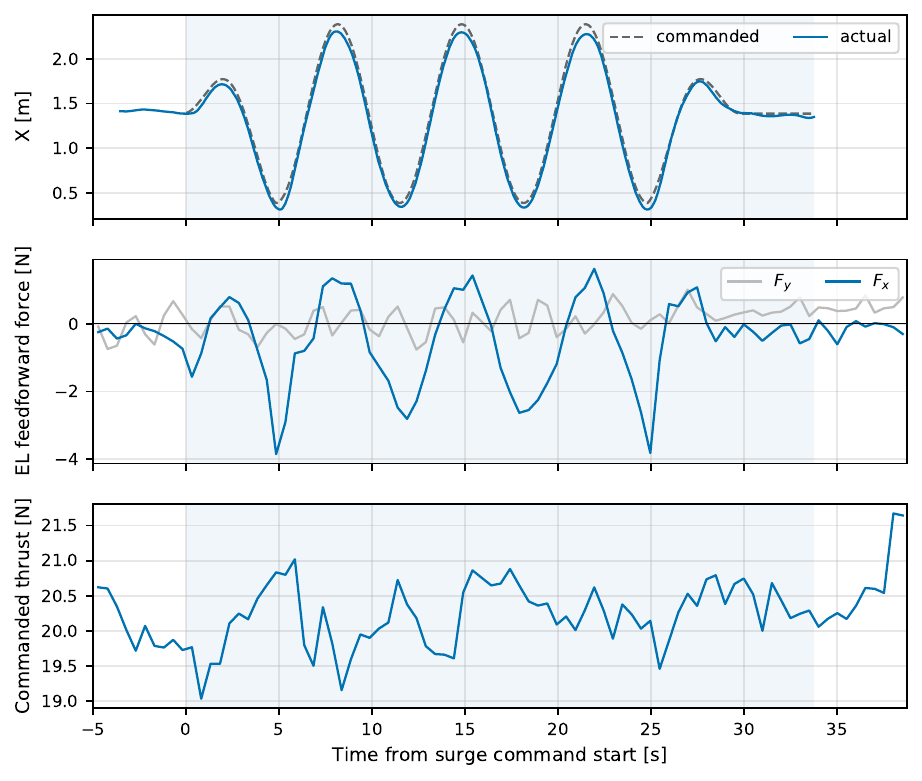}
\caption{Feedforward of the coupled EL model extracted from the CT controller log during Case~2 (shaded: surge command window). The commanded longitudinal feedforward force swings between $-3.9$ and $+1.6$~N (hover band within $\pm 1$~N) and tracks the commanded surge acceleration with
$|r| = 0.90$; its magnitude matches the inertial force $m\,a$.}
\label{fig:case2_coupling}
\end{figure}

Fig.~\ref{fig:case2_coupling} shows the coupled EL feedforward extracted from the CT controller log during Case~2. This is a base-side signal, the force commanded to the vehicle. In the translational rows of~(\ref{eq:ct_law}) the gravity vector cancels the
$g\mathbf{e}_3$ term of~(\ref{eq:qddot_des}), resulting in
\begin{equation}
\mathbf{f}_W = m_{\mathrm{total}}\,\mathbf{a}_d
+ \mathbf{M}_{tr}\,\ddot{\boldsymbol{\Phi}}_{d}
+ \mathbf{M}_{t\eta}\,\ddot{\boldsymbol{\eta}}_{d}
+ \mathbf{C}_{t}\,\dot{\mathbf{q}},
\label{eq:base_row}
\end{equation}
where $\mathbf{M}_{tr}$ and $\mathbf{M}_{t\eta}$ are the translation--rotation and translation--joint blocks of the mass matrix, derived in~\cite{25} (Eqs.~(53)--(55) and~(59)), and $\mathbf{C}_{t}\dot{\mathbf{q}}$ contains the velocity-product terms. Without the arm, all three terms are zero; everything beyond the first term is therefore the contribution of the arm. The signal is mainly determined by the first term; it is the force needed to hold the weight and to track the commanded acceleration; with a thrust magnitude between $19$ and $21$~N. The arm terms are small; the reaction of the arm links,
$\mathbf{M}_{t\eta}\ddot{\boldsymbol{\eta}}_{d}$, is below $0.1$~N and varies at the arm frequency, not visible in the base-side graph. In addition, $\mathbf{M}_{tr}\ddot{\boldsymbol{\Phi}}_{d}$ and the velocity-product terms are second order and the arm contributes its $2.3$--$2.6\%$ mass share to $m_{\mathrm{total}}$. Therefore, the coupling terms acting on the base due to the arm movement are small, bounded by the mass ratio. What the figure verifies is that the model force ($\mathbf{f}_W $) follows the commanded base motion; the longitudinal feedforward force swings between $-3.9$ and $+1.6$~N, and its correlation with the commanded surge acceleration is $|r| = 0.90$ (since the commanded acceleration of the sinusoidal reference~(\ref{eq:surge}) is proportional to the commanded displacement, the correlation is computed on the commanded position directly, without numerical differentiation). This confirms that the model-based force computation is active in the thrust command; the PD baseline commands the point-mass thrust of the geometric law, the first term of~(\ref{eq:base_row}) alone. The arm side, where the coupling terms are not small, is examined in Section~\ref{sec:synthesis}.

On the arm side, Table~\ref{tab:results} shows that the Joint~2 advantage of Case~1 is also present under base excitation; the Joint~2 RMSE is $29\%$ lower under CT ($0.031$ vs.\ $0.043$~rad; mean error $47\%$ lower), while PD again reaches only $87\%$ of the commanded amplitude. The Joint~1 RMSE is also lower under CT, by a smaller margin ($0.034$ vs.\ $0.038$~rad). This smaller margin is attributed to the start of the arm reference rather than to a sustained overshoot. The reference~(\ref{eq:arm_traj}) begins with a velocity step on Joint~1 and a position step on Joint~2, and the feedforward controller responds more strongly to this step than the PD controller; the first CT cycle overshoots to $0.44$~rad, which raises the CT peak-to-peak Joint~1 amplitude to $132\%$ of the command (PD $103\%$); excluding that first cycle the amplitude is $115\%$ (PD $96\%$). The same exclusion (the first $2$~s of the joint window) lowers the Joint~1 RMSE to $0.026$ (CT) vs.\ $0.036$~rad (PD), changes the Case~2 joint-norm difference from $-20\%$ to $-30\%$, and leaves the Joint~2 advantage of every case unchanged or larger (Case~3: $-72\%$). The full-window values are nevertheless reported throughout, as the more conservative choice. The end-effector error is lower under CT on both metrics (RMSE $11.6$ vs.\ $14.2$~mm; mean $7.6$ vs.\ $11.4$~mm).

\subsection{Case~3: Helical Trajectory with Simultaneous Arm Motion}
\label{sec:case3}

In this experiment, the quadrotor tracks a helix of radius $R = 1$~m with a vertical sinusoid of amplitude $A_z = 0.3$~m, both at $0.08$~Hz,
\begin{equation}
\begin{array}{l}
x_d = x_0 + R\cos(\omega_h t),\quad y_d = y_0 + R\sin(\omega_h t),\\[2pt]
z_d = z_0 + A_z\sin(\omega_h t),\quad \omega_h = 2\pi\cdot 0.08~\mathrm{rad/s},
\end{array}
\label{eq:helix}
\end{equation}
for three rotation/cycles ($37.5$~s), while the arm tracks the sinusoidal references~(\ref{eq:arm_traj}). This scenario combines circular and vertical base motion and is the most complex base motion of the campaign of the campaign, sustained over $\approx 19$ arm cycles.

\begin{figure}[t]
\centering
\includegraphics[width=0.9\columnwidth]{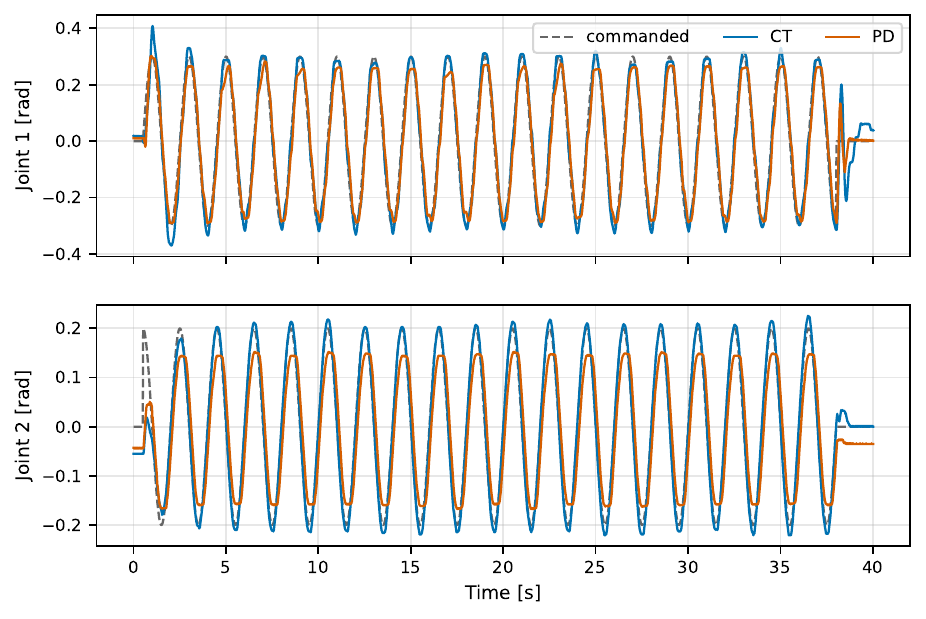}
\caption{Arm joint tracking during Case~3. \textit{Top}: Joint~1. \textit{Bottom}: Joint~2. PD reaches $80\%$ of the commanded Joint~2 amplitude; CT tracks the full command (Joint~2 RMSE $0.0215$ vs.\ $0.0472$~rad on this pair, $-54\%$).}
\label{fig:case3_joints}
\end{figure}

\begin{figure}[t]
\centering
\includegraphics[width=0.9\columnwidth]{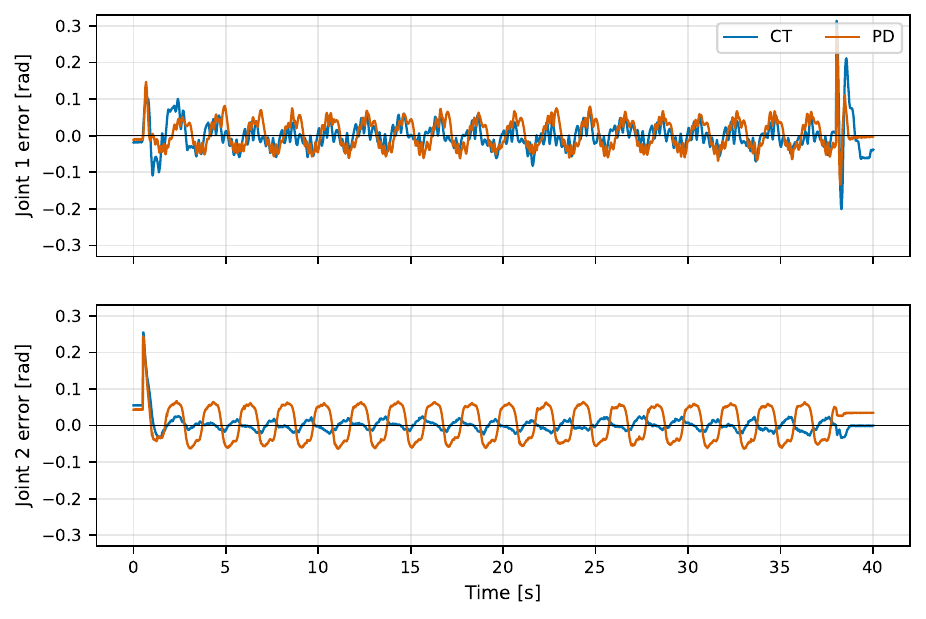}
\caption{Arm joint tracking errors during Case~3, shared scales. \textit{Top}: Joint~1. \textit{Bottom}: Joint~2. The PD Joint~2 error is a $\pm 0.06$~rad square wave at the arm frequency, while the CT error remains near zero between brief transients (mean $0.012$ vs.\
$0.043$~rad on this pair). The spikes at $t \approx 1$~s and $t \approx 38$~s are trajectory start and endpoint transients.}
\label{fig:case3_errors}
\end{figure}

Fig.~\ref{fig:case3_joints} shows the joint tracking over the three full loops during Case 3. The Joint~2 amplitude behavior of Case~1 persists under the full 3-D base motion; PD reaches $80$--$82\%$ of the commanded Joint~2 amplitude, with the same flattening near the peaks, while CT tracks the command throughout. Fig.~\ref{fig:case3_errors} shows the
corresponding tracking errors during Case 3. The PD Joint~2 error is a $\pm 0.06$~rad square wave at the arm frequency, i.e., an error present in every cycle, whereas the CT error remains near zero between brief transients. This is the largest arm effect of the campaign (Table~\ref{tab:results}, averages over both pairs): Joint~2 RMSE $0.020$ vs.\ $0.046$~rad ($-55\%$), Joint~2 mean error $0.012$ vs.\ $0.042$~rad ($-71\%$), and joint error norm RMSE $0.042$ vs.\ $0.060$~rad ($-30\%$). The advantage is also present in task space; the end-effector error decreases from $14.8$ to $11.2$~mm RMSE ($-24\%$) and from $12.0$ to $7.5$~mm mean ($-38\%$). Base tracking is again comparable (first pair); the norm RMSE marginally favors PD ($0.190$ vs.\ $0.207$~m) and the mean error marginally favors CT ($0.121$ vs.\ $0.131$~m). The CT run of the second pair is excluded from the base comparison because of a vehicle-side altitude anomaly (a sustained sag with a transient $1.85$~m excursion and recovery, present throughout the run and under investigation on the flight-controller logs); its arm data, recorded independently of the base loop, is unaffected and gives the best arm tracking of the campaign.

\subsection{Discussion}
\label{sec:synthesis}

\begin{figure}[t]
\centering
\includegraphics[width=0.75\columnwidth]{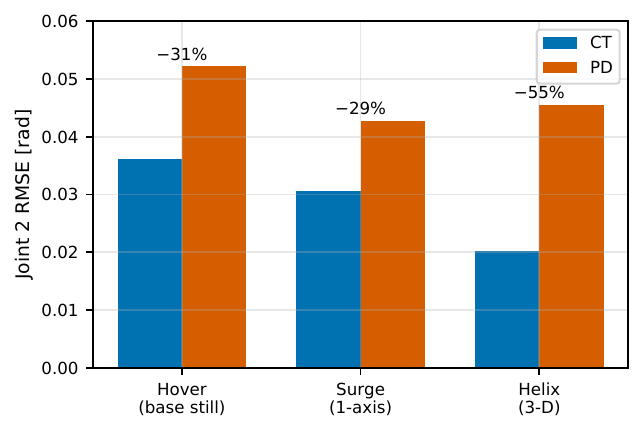}
\caption{Joint~2 tracking RMSE by case (averages per case): $-31\%$ at hover, $-29\%$ under surge, $-55\%$ under the helix; the mean-error values are $-58\%$, $-47\%$, $-71\%$.}
\label{fig:dose_response}
\end{figure}

\begin{figure}[t]
\centering
\includegraphics[width=0.9\columnwidth]{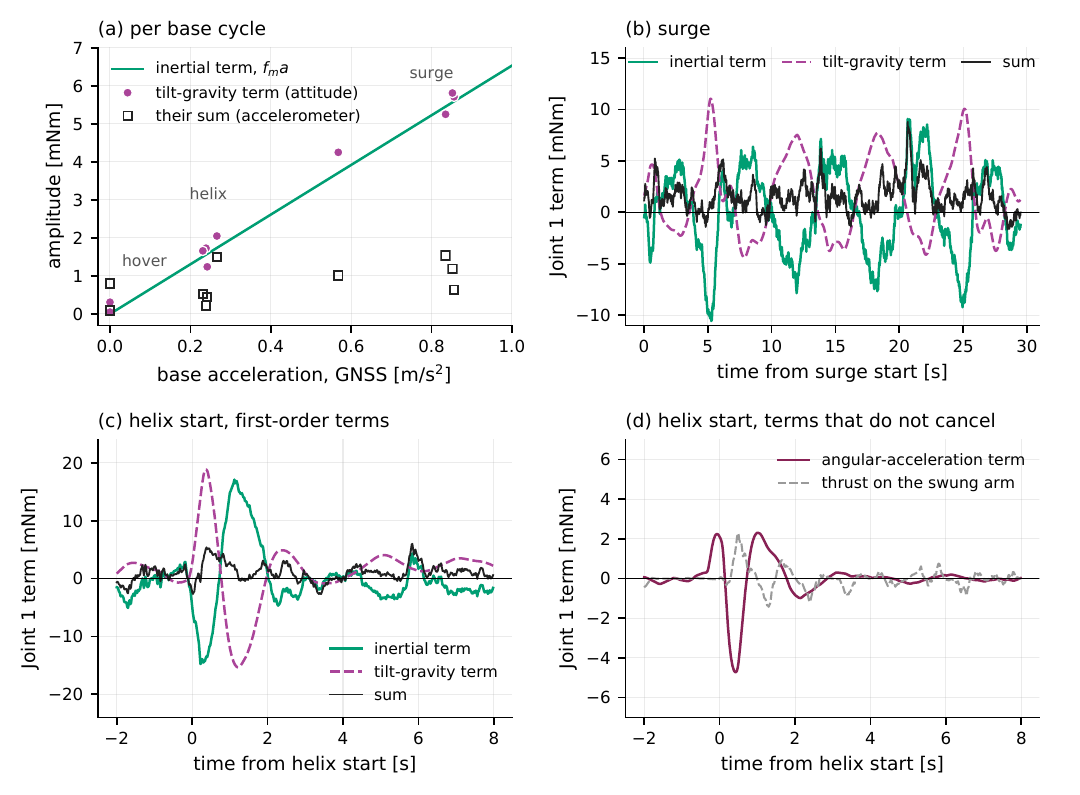}
\caption{Base-to-arm coupling terms on Joint~1, computed from the model on the measured states of the CT flights (a)~Amplitude per base cycle against the base acceleration (b)~Surge (c),~(d)~Start of the helix}
\label{fig:arm_coupling}
\end{figure}

Table~\ref{tab:results} and Figs.~\ref{fig:dose_response} and \ref{fig:arm_coupling} summarize the results across the three cases. Several observations are noted.

\textit{Arm tracking}: The Joint~2 RMSE is lower under CT in every case; $-31\%$, $-29\%$, $-55\%$ in the order hover, surge, helix (Fig.~\ref{fig:dose_response}), and the mean error $-58\%$, $-47\%$, $-71\%$. The arm reference starts and ends with a step in every run; during the first arm cycle the Joint~2 error is similar for both controllers ($0.05$--$0.09$~rad), and these transients weigh more in the shorter runs (7, 15 and 19 arm cycles), which lowers the full-run percentages at hover and in the surge. Between the two transients, i.e., without the first arm cycle and the $2$~s after the end of the reference, the CT Joint~2 RMSE is $0.011$--$0.018$~rad in the three cases against $0.037$--$0.050$~rad for the PD baseline ($78\%$, $52\%$ and $73\%$ lower). The advantage is therefore of the same size at hover and under the most complex base motion of the campaign.

\textit{Feedforward}: The recorded CT arm feedforward (taken directly from the bag files) consists of the arm's own dynamics and coupling torques of the model and the identified Coulomb term, as in~(\ref{eq:ct_ff}). After subtracting the Coulomb term, which is known from the bench identification and the reference velocity, what remains (the remainder) is the arm part of~(\ref{eq:tau_partition}),
\begin{equation}
\boldsymbol{\tau}_{\mathrm{arm}} =
\mathbf{M}_{\eta\eta}\ddot{\boldsymbol{\eta}}
+ \mathbf{M}_{q\eta}^{\top}\ddot{\mathbf{q}}_{b}
+ \mathbf{C}_{\eta\eta}\dot{\boldsymbol{\eta}}
+ \mathbf{C}_{\eta q}\dot{\mathbf{q}}_{b}
+ \mathbf{G}_{\eta}(\boldsymbol{\Phi},\boldsymbol{\eta}),
\label{eq:arm_row}
\end{equation}
where $\mathbf{q}_b = [\mathbf{p}^\top,\ \boldsymbol{\Phi}^\top]^\top$
contains the base coordinates, and the accelerations are the desired
values from~(\ref{eq:qddot_des}).

On Joint~2, the light distal link, the friction term dominates the feedforward; the Coulomb term accounts for $0.018$--$0.019$~Nm of the $0.019$--$0.020$~Nm RMS total. The remainder is $0.001$--$0.005$~Nm (RMS). The Joint~2 advantage is therefore attributed to the identified friction feedforward, which removes the friction deadband in which the PD controller stalls (Case~1). The remainder, although small, still contributes; without the feedforward, the shared loop would need a position error of $0.003$--$0.017$~rad ($0.001$--$0.005$~Nm divided by $0.3$~Nm/rad) to generate this torque.

On Joint~1, which carries the whole arm, the friction term no longer dominates the feedforward; the remainder is $0.007$--$0.008$~Nm (RMS) at hover and consists of the torques of the arm's own motion, $\mathbf{M}_{\eta\eta}\ddot{\boldsymbol{\eta}}$, $\mathbf{C}_{\eta\eta}\dot{\boldsymbol{\eta}}$ and the joint-angle part of $\mathbf{G}_{\eta}$, which the PD baseline does not compensate. The CT Joint~1 mean error is lower in all five pairs.

The other terms of~(\ref{eq:arm_row}) describe the effect of the base motion to the arm; the inertial coupling of the base linear acceleration in $\mathbf{M}_{q\eta}^{\top}\ddot{\mathbf{q}}_{b}$, the attitude-dependent part of $\mathbf{G}_{\eta}$ (gravity modulated by the vehicle tilt), the Coriolis coupling $\mathbf{C}_{\eta q}\dot{\mathbf{q}}_{b}$, and the angular-acceleration part $\mathbf{M}_{\eta\Phi}\ddot{\boldsymbol{\Phi}}$. The first two are first order in the base acceleration. In~\cite{25}, the translational coupling block and the joint gravity terms are both built from the same mass/position derivatives $\sum_i m_i\,\partial\mathbf{p}^b_i/\partial\eta_j$ (Eqs.~(59) and~(76)--(77)); at the hanging pose (both joints zero) this vector corresponds to the first moment of the mass carried by the joint, $m_1 l_{c1} + m_2 (L_1 + l_{c2}) = 0.0065$~kg\,m for Joint~1 with the identified values ($0.0058$~kg\,m in the controller model). Each of the two terms is therefore $6.5$~mNm per m/s$^2$ of base acceleration, and they have opposite signs, since the vehicle produces its acceleration by tilting ($\theta \approx \ddot{x}_d/g$).

The base-to-arm coupling terms grow with the base acceleration, as the model predicts, see Fig.~\ref{fig:arm_coupling}. Both first-order terms were evaluated from~(\ref{eq:arm_row}) on the measured states of the CT flights; the tilt term from the measured attitude, and their sum from the accelerometer, which measures the base acceleration minus gravity in the body frame. For each base cycle the amplitude at the base frequency ($0.15$~Hz in the surge, $0.08$~Hz in the helix) was extracted; the torques of the arm's own motion follow the arm cycle ($0.5$~Hz) and do not contribute at that frequency. The tilt term increases with the base acceleration, obtained from the GNSS position record, at $6.5$~mNm per m/s$^2$ ($r = 0.99$ over 10 base cycles, Fig.~\ref{fig:arm_coupling}a), from at most $0.3$~mNm at hover to $1.2$--$2.1$~mNm in the helix and $4.3$--$5.8$~mNm in the surge, and the inertial term balances it (Fig.~\ref{fig:arm_coupling}b). Their sum is not zero, since forces other than the thrust (aerodynamic drag, wind) also act on the vehicle; it stays at $1$--$2$~mNm. At the start of the helix each term reaches $16$--$19$~mNm and their sum stays at about $5$~mNm (Fig.~\ref{fig:arm_coupling}c). The Coriolis and angular-acceleration terms are second order in the steady part of the maneuvers (the angular-acceleration term is $0.1$--$0.2$~mNm RMS); at the start of the helix the angular-acceleration term reaches $4$--$5$~mNm, and the thrust variation acting on the arm when it is swung away from the thrust axis $1$--$2$~mNm (Fig.~\ref{fig:arm_coupling}d). On Joint~2 the first moment is $m_2 l_{c2} = 0.0006$~kg\,m, about ten times smaller, and the base-driven terms remain very small.

On this platform the tracking gain therefore comes from the friction, gravity and inertia terms of the model. The identified Coulomb friction of the geared servos ($18$--$20$~mNm, Table~\ref{tab:platform}) is large against the proportional gains of the shared joint loop ($0.5$ and $0.3$~Nm/rad); without the feedforward the loop needs an error of $0.04$--$0.07$~rad to overcome it ($0.018/0.5$ and $0.020/0.3$, the friction deadband of Section~\ref{sec:case1}), which is the level of the PD error (Fig.~\ref{fig:case3_errors}). In the same terms, the net base-to-arm torque of $1$--$2$~mNm (Fig.~\ref{fig:arm_coupling}b) corresponds to $0.002$--$0.004$~rad on Joint~1 ($1$--$2$~mNm divided by $0.5$~Nm/rad). The coupling terms are not small individually; at the start of the helix each reaches $16$--$19$~mNm, the level of the joint friction (Fig.~\ref{fig:arm_coupling}c). Their net torque remains small because the vehicle accelerates only by tilting; for the arm hanging along the thrust axis the two translational terms are then equal and opposite to first order. When another force acts on the vehicle (wind, contact), the two terms no longer balance, and the joint receives the $6.5$~mNm per m/s$^2$ given above for the acceleration caused by this force.

\textit{Base tracking}: An improvement in arm tracking could in principle be obtained at the expense of the vehicle; the moving arm reacts on the base, the CT controller drives the arm through a larger amplitude than the PD controller, and its thrust command differs from the baseline. Table~\ref{tab:results} shows no such effect; the base tracking of the two controllers is comparable in all three cases. This is consistent with the minimal arm-to-vehicle mass ratio of $2.3$--$2.6\%$ (lightweight arm reaction forces of the order of $0.1$~N against a $\approx 20$~N hover thrust). This result is robust to the analysis window; applying symmetric start-cuts of $2$, $3$, and $5$~s to both controllers never changes the base ordering.

\textit{Actuation effort}: The torque rows of Table~\ref{tab:results} quantify the actuation cost. CT uses $0.037$--$0.040$~Nm RMS on Joint~2 against $0.030$--$0.033$~Nm for PD ($\approx +20$--$25\%$), and $15$--$20\%$ more on Joint~1. Both controllers operate far from saturation in every run; RMS torques are $8$--$10\%$ (Joint~1) and $20$--$27\%$ (Joint~2) of the respective limits, about $99\%$ of the recorded torque samples are below $40\%$ of the limits, and no sample reaches a limit. This additional torque is the cost of the full commanded amplitude, which PD does not reach.

\textit{Replication}: The arm advantage was also obtained on the previous generation of the platform, which used an earlier build of the arm, the earlier friction constants ($F_s = 0.015$~Nm on both joints, $F_{v,2} = 0.02$~Nm\,s/rad), and a slower companion computer (feedforward at $\approx 50$~Hz, servo bridge at $62.5$~Hz, odometry at $6$~Hz). In the same-session helix pair of that campaign, CT reduced the joint error norm RMSE by $24\%$ ($0.070$ vs.\ $0.092$~rad) and the Joint~2 RMSE by $48\%$ ($0.035$ vs.\ $0.067$~rad; mean error $-51\%$), with the same Joint 2 flattening in the PD trace; the measured Joint~2 peak was $0.135$~rad under PD against the commanded $0.2$~rad ($0.181$~rad under CT). In the second helix pair, the CT run was flown in wind gusting to $30$~mph against a PD run from a calm evening of the same day, and the arm advantage persisted ($-14\%$ norm RMSE, Joint~2 $-44\%$). The advantage was also present in both surge pairs of that campaign ($-25\%$ on a windy day and $-31\%$ on a calm day; Joint~2 $-39$). Every one of the four CT runs achieved a lower joint error norm RMSE than every one of the four PD runs ($0.060$--$0.072$ vs.\ $0.083$--$0.092$~rad), and the same holds for the Joint~2 RMSE ($0.031$--$0.041$ vs.\ $0.056$--$0.067$~rad). Base tracking is not compared across the two
generations, since on the previous stack it was dominated by the reduced computation and odometry rates under both controllers. The arm advantage is therefore not specific to the arm build, the identified friction values, or the loop rates of the flown configuration. On the bench, the same comparison gave $-34\%$ joint error norm RMSE on the previous arm and $-37\%$ on the current arm after the identification.

\section{Conclusions}
\label{sec:conclusion}

This work presents the implementation of the hybrid geometric computed torque controller of~\cite{25} on the PX4 autopilot framework and its validation in two steps; SITL simulation and outdoor flight experiments on a quadrotor UAV with an attached 2-DOF planar manipulator. The future-work items stated in~\cite{25} were completed; the experimental validation of the controller, and a dedicated identification of the arm joint friction, which gave a Joint~2 viscous coefficient $2.7$ times the simulation-model value used before identification. In the simulation, the cross-simulator comparison against the RotorS implementation characterized for the first time the cost of the \texttt{AttitudeTarget} interface for coupled aerial manipulation controllers; the Joint~2 actuator effort reduction of $88$--$93\%$ holds in both PX4 SITL scenarios, while the position tracking improvement narrows from $34$--$52\%$ to $4$--$19\%$, attributed to PX4's inner attitude loop partially absorbing the
position compensation, with a contribution from the smaller arm-to-vehicle mass ratio of the heavier platform.

In the flight, the two controllers share the identical joint PD loop and differ only in the model-based feedforward; the flights therefore isolate the contribution of the coupled Euler--Lagrange model on real hardware. The benefit is on the arm side and is present in every case, with a Joint~2 RMSE reduction of $29$--$55\%$ ($47$--$71\%$ in mean error), and the flight data attribute it to the individual model terms; on the distal joint the identified friction feedforward removes the friction deadband in which the PD baseline stalls, and on the proximal joint the feedforward supplies the gravity and inertia torques that the baseline leaves to the joint loop. The base-to-arm coupling terms grow with the base acceleration as the model predicts, and at the start of the helix each reaches the level of the joint friction. For the arm hanging along the thrust axis the two translational terms are equal and opposite to first order, so in free flight their net torque is small and on this platform the tracking gain comes from the friction, gravity and inertia terms; this balance does not hold when a force other than the thrust acts on the vehicle, as in contact or cooperative transport. In the thrust command the model force follows the commanded base acceleration. Base tracking remains comparable under both controllers in all three cases, consistent with the $2.3$--$2.6\%$ arm-to-vehicle mass ratio, and the arm-side advantage comes at a modest actuation cost ($15$--$25\%$ higher joint torque RMS, far from saturation). The flights confirm the tracking prediction of the simulation step; through the \texttt{AttitudeTarget} interface the arm-side advantage transfers to hardware, while the base-side advantage is absorbed by the autopilot's inner attitude loop. The arm reference begins with a step in every run (in the surge pair the resting Joint~1 was $0.40$~rad from the first reference sample under CT and $0.22$~rad under PD); the resulting start transient is expected to be removed by starting the reference from the measured joint state. The arm advantage was also obtained on the previous hardware generation of the platform.

Future work will focus on three directions. First, the campaign will be repeated with three or more repetitions per condition, flown by an automated flight procedure developed for the platform, to place statistical bounds on the reported effects; in that campaign the arm reference will be initialized from the measured joint state and the friction feedforward will be adjusted under flight conditions. The PD baseline will also be flown with the identified Coulomb feedforward added, as a partially model-based controller, so that the comparison against the full feedforward isolates the contribution of the remaining terms of the coupled EL law, the rigid-body and coupling torques. Second, the ROS~2 uXRCE-DDS interface, which exposes direct torque and thrust setpoints, will be investigated; removing the \texttt{AttitudeTarget} abstraction will test on hardware whether the base-side tracking advantage observed in RotorS~\cite{25} can be recovered. Third, the platform will be extended to end-effector payloads, which raise the arm-to-vehicle mass ratio into the range where a base-side benefit is expected, to faster arm motion, which strengthens the coupling excitation, and to the cooperative transport of a shared payload by two vehicles.


\backmatter

\bmhead{Author Contributions}{S.C.B., C.S.T. and K.P.V. contributed to the study conception and design; material preparation, data collection and analysis were performed by S.C.B., C.S.T. and K.P.V. The robotic arm was developed under the guidance of S.C.B., with contributions from L.B. and O.A. to its design and assembly; L.B. piloted the flight experiments. The first draft of the manuscript was written by S.C.B., and C.S.T. and K.P.V. commented on previous versions of the manuscript. All authors have read and agreed to the published version of the manuscript.}
\bmhead{Funding}{Stamatina C. Barakou is a Fulbright Scholar, and this work was financially supported by the State Scholarships Foundation (IKY), Greece.}
\bmhead{Data Availability}{The original contributions presented in this study are included in the article. Further inquiries can be directed to the corresponding author.} 
\bmhead{Conflicts of Interest}{No known conflicts of interest.} 


\bibliography{experiments}

@article{1,
title = {Aerial Manipulation: A Literature Review},
author = {Fabio Ruggiero and Vincenzo Lippiello and Anibal Ollero},
journal = {IEEE Robotics and Automation Letters},
volume = {3},
number = {},
pages = {1957-1964},
year = {2018}
}

@article{2,
title = {Control and path planning of quadrotor aerial vehicles for search and rescue},
author = {H.A.F. Almurib and P.T. Nathan and T.N. Kumar},
journal = {SICE Annual Conference},
volume = {},
number = {},
pages = {700-705},
year = {2011}
}

@article{5,
title = {Aerial Robotics Cooperative Assembly System},
author = {},
journal = {EU Research},
volume = {},
number = {},
pages = {},
year = {2011-2015}
}

@article{7,
title = {Insertion tasks using an aerial manipulator},
author = {Christopher Korpela and Matko Orsag and Todd Danko and Paul Oh},
journal = {IEEE International Conference on Technologies for Practical Robot Applications (TePRA)},
volume = {},
number = {},
pages = {},
year = {2014}
}

@article{8,
title = {Aerial manipulation-A literature survey},
author = {Hossein {Bonyan Khamseh} and Farrokh Janabi-Sharifi and Abdelkader Abdessameud},
journal = {Robotics and Autonomous Systems},
volume = {107},
number = {},
pages = {221-235},
year = {2018}
}

@article{10,
title = {Control Strategies for Real-Time Aerial Manipulation With Multi-Dof Arms: A Survey},
author = {Stamatina C. Barakou and Costas S.anis},
journal = {2025 International Conference on Unmanned Aircraft Systems (ICUAS)},
volume = {},
number = {},
pages = {139-146},
year = {2025}
}

@article{14,
title = {Aerial Manipulation using Model Predictive Control for Opening a Hinged Door},
author = {Dongjae Lee and Hoseong Seo and Dabin Kim and H. Jin Kim},
journal = {IEEE International Conference on Robotics and Automation (ICRA)},
volume = {},
number = {},
pages = {},
year = {2020}
}

@article{15,
title = {Modeling and control for aerial manipulation based on center of inertia on SE(3)},
author = {Pin Guo and Kun Xu and Huichao Dening},
journal = {Nonlinear Dynamics},
volume = {111},
number = {},
pages = {369–389},
year = {2023}
}

@article{17,
title = {Computed Torque Control of an Aerial Manipulation System with a Quadrotor and a 2-DOF Robotic Arm},
author = {Nebi Bulut and Ali Turgut and Kutluk Bilge Arikan},
journal = {16th International Conference on Informatics in Control, Automation and Robotics},
volume = {},
number = {},
pages = {},
year = {2019}
}

@article{18,
title = {Geometric tracking control of a quadrotor UAV on SE(3)},
author = {Taeyoung Lee and Melvin Leok and N. Harris McClamroch},
journal = {49th IEEE Conference on Decision and Control (CDC)},
volume = {},
number = {},
pages = {},
year = {2010}
}

@article{19,
title = {Robotics: Modelling, Planning and Control},
author = {Bruno Siciliano and Lorenzo Sciavicco and Luigi Villani and Giuseppe Oriolo},
journal = {Springer},
volume = {},
number = {},
pages = {},
year = {2009}
}

@article{20,
title = {Aerial Manipulation Using a Quadrotor with a Two DOF Robotic Arm},
author = {Suseong Kim and Seungwon Choi and H. Jin Kim},
journal = {IEEE/RSJ International Conference on
Intelligent Robots and Systems (IROS)},
volume = {},
number = {},
pages = {4990-4995},
year = {2013}
}

@article{24,
title = {Robot Modeling and Control},
author = {Mark W. Spong and Seth Hutchinson and M. Vidyasagar},
journal = {},
volume = {},
number = {},
pages = {},
year = {2005}
}

@article{25,
title = {Hybrid Geometric Computed Torque Control of a Quadrotor with an Attached 2-DOF Robotic Arm},
author = {Stamatina C. Barakou and Costas S. Tzafestas and Kimon P. Valavanis},
journal = {MDPI Drones},
volume = {10},
number = {4},
pages = {274},
year = {2026}
}

@article{26,
title = {Coupling Disturbance Modeling and Compensation
for Aerial Manipulator in Highly Dynamic Motion},
author = {Zhan Li and Hai Li and Quman Xu and Xinghu Yu and Michael V. Basin},
journal = {IEEE TRANSACTIONS ON CYBERNETICS},
volume = {55},
number = {1},
pages = {},
year = {2025}
}

@article{27,
title = {Modeling and Motion Control of a Fully Actuated Multirotor for Aerial Manipulation Using PX4 and ROS2},
author = {Tareq Aziz Hasan Alqutami and Matthew W. Dunnigan and Yvan Petillot},
journal = {2024 9th International Conference on Mechatronics Engineering (ICOM)},
volume = {},
number = {},
pages = {},
year = {2024}
}

@article{29,
title = {PX4: A node-based multithreaded open source robotics framework for deeply embedded platforms},
author = {Lorenz Meier and Dominik Honegger and Marc Pollefeys},
journal = {2015 IEEE International Conference on Robotics and Automation (ICRA)},
volume = {},
number = {},
pages = {},
year = {2015}
}

@article{30,
title = {6D interaction control with aerial robots:
The flying end-effector paradigm},
author = {Markus Ryll and Giuseppe Muscio and Francesco Pierri and Elisabetta Cataldi and Gianluca Antonelli and Fabrizio Caccavale and
Davide Bicego and Antonio Franchi},
journal = {The International Journal of
Robotics Research},
volume = {},
number = {},
pages = {},
year = {2019}
}

@article{31,
title = {Vision-Guided Aerial Manipulation
Using a Multirotor with a Robotic Arm},
author = {Suseong Kim and Hoseong Seo and Seungwon Choi and H.Jin Kim},
journal = {IEEE TRANSACTIONS ON MECHATRONICS},
volume = {},
number = {},
pages = {},
year = {2016}
}

@article{32,
title = {Robust Control of An Aerial Manipulator Based on A Variable Inertia Parameters Model},
author = {Guangyu Zhang and Yuqing He and Bo Dai and Feng Gu and Jianda Han and Guangjun Liu},
journal = {IEEE TRANSACTIONS ON INDUSTRIAL ELECTRONICS},
volume = {67},
number = {11},
pages = {9515–9525},
year = {2020}
}

@article{33,
title = {Dynamic and Friction Parameters of an Industrial Robot: Identification, Comparison and Repetitiveness Analysis},
author = {Lei Hao and Roberto Pagani and Manuel Beschi and Giovanni Legnani},
journal = {MDPI Robotics},
volume = {10},
number = {1},
pages = {49},
year = {2021}
}

@article{34,
title = {Aerial manipulation robot composed of an autonomous helicopter and a 7 degrees of freedom industrial manipulator},
author = {K. Kondak and F. Huber and M. Schwarzbach and M.Laiacker and D. Sommer and M. Bejar and A. Ollero},
journal = {IEEE International Conference on Robotics and Automation (ICRA)},
volume = {},
number = {},
pages = {2107–2112},
year = {2014}
}

@article{35,
title = {Control of a multirotor outdoor aerial manipulator},
author = {G. Heredia and A.E. Jimenez-Cano and I. Sanchez and D. Llorente and V. Vega and J. Braga and J.A. Acosta and A. Ollero},
journal = {IEEE/RSJ International Conference on Intelligent Robots and Systems},
volume = {},
number = {},
pages = {3417-3422},
year = {2014}
}

\end{document}